\documentclass[10pt,twocolumn,letterpaper]{article}

\usepackage[pagenumbers]{cvpr} 

\definecolor{cvprblue}{rgb}{0.21,0.49,0.74}
\usepackage[pagebackref,breaklinks,colorlinks,allcolors=cvprblue]{hyperref}

\usepackage[utf8]{inputenc}
\usepackage[T1]{fontenc}

\usepackage{graphicx}
\usepackage{pifont}
\usepackage{wrapfig}
\usepackage[dvipsnames]{xcolor}
\usepackage{subcaption}
\usepackage{mathtools}
\usepackage{amsthm}
\usepackage{amssymb}
\usepackage{booktabs}
\usepackage{algorithm}
\usepackage{algpseudocode}
\usepackage{multirow}
\usepackage{enumitem}
\usepackage{dsfont} 
\usepackage{bm}
\usepackage{rotating}
\usepackage{microtype}
\usepackage{nicefrac}
\usepackage[pagebackref,breaklinks,colorlinks]{hyperref}
\hypersetup{colorlinks=true, allcolors=blue}

\usepackage{upgreek}

\newcommand{\vSigma}{\mathbf{\Sigma}}

\def\vmu{{\bm{\mu}}}

\def\vc{{\bm{c}}}

\def\vp{{\bm{p}}}

\def\vr{{\bm{r}}}
\def\vs{{\bm{s}}}

\def\vv{{\bm{v}}}

\def\vx{{\bm{x}}}

\def\mF{{\bm{F}}}

\def\mM{{\bm{M}}}

\DeclareMathAlphabet{\mathsfit}{\encodingdefault}{\sfdefault}{m}{sl}
\SetMathAlphabet{\mathsfit}{bold}{\encodingdefault}{\sfdefault}{bx}{n}

\definecolor{fsblue}{HTML}{1757B0}
\definecolor{fsgray}{HTML}{6B6A64}
\definecolor{fsred}{HTML}{D8343A}

\def\confName{CVPR}
\def\confYear{2027}

\title{Conformal Uncertainty Calibration for 3D Gaussian Splatting} 

\author{%
  Melis Öcal$^{1,2,}$\thanks{Corresponding author: \texttt{b.m.ocal@uva.nl}} \quad Alexander Timans$^{1,2}$ \quad Putri A. Van der Linden$^2$ \\ Christian A. Naesseth$^{1,2}$ \quad Eric Nalisnick$^3$ \quad Sezer Karaoğlu$^{1,2}$ \quad Theo Gevers$^{1,2}$ \\
  $^1$UvA-Bosch Delta Lab \quad $^2$University of Amsterdam \quad 
  $^3$Johns Hopkins University
}

\usepackage{fancyhdr}

\fancypagestyle{preprintfirst}{%
  \fancyhf{}
  \fancyfoot[L]{\footnotesize\textit{Preprint.}}
  \fancyfoot[C]{\thepage}
  
}

\begin{document}
\pagestyle{preprintfirst}
\maketitle
\thispagestyle{preprintfirst}
\begin{abstract}
3D reconstruction from images is a fundamentally ambiguous task. Ground-truth 3D representations are rarely available, and reconstructions are vulnerable to errors and uncertainties arising from multiple sources, including sparse views, occlusions, and optimization effects. Existing uncertainty methods provide a variety of scores, but are often designed around particular sources of error or downstream applications. We instead propose conformal prediction as a flexible and unifying approach for calibrating such scores in the predictive image space, where ground-truth views are available. Our approach accommodates a wide range of uncertainty scores and yields pixel-wise prediction sets for novel views with finite-sample, distribution-free coverage guarantees. Applied to 3D Gaussian Splatting, we demonstrate its use through calibrated uncertainty maps and downstream tasks such as active view selection, free-space assertion, and risk-controlled pruning. Overall, our results position conformal prediction as a convenient framework for uncertainty-aware decision-making in 3D reconstruction. 
\end{abstract}


\section{Introduction}
\label{sec:intro}

The reconstruction of three-dimensional (3D) objects or scenes from 2D images and the synthesis of novel views are central tasks in computer vision, with applications in gaming \cite{xia2025drawer}, virtual and augmented reality \cite{jiang2024vr}, content generation \cite{xiang2025structured}, and robotics \cite{yan2024gs}. Recent technical advances in the field include neural radiance fields (NeRF) \cite{mildenhall2021nerf}, which learn implicit scene representations, and 3D Gaussian Splatting (3D-GS) \cite{kerbl20233d}, an explicit representation that enables high-quality and efficient novel-view rendering.

Nonetheless, learning reconstructions from a finite set of images is inherently ambiguous, with errors arising from sources such as sparse observations \cite{tan2025uncertainty}, occlusions and distractors \cite{kulhanek2024wildgaussians, sabour2023robustnerf}, and representational
redundancy \cite{hanson2025pup}. Quantifying the associated uncertainty can help identify such unreliable regions, provide a signal for addressing errors, and support downstream decisions, for example in navigation planning \cite{chen2024survey, gao2026uncertainty}. Even communicating uncertainty can aid decision-making by widening the information scope
\cite{begoli2019need, padilla2021uncertain, hollermann2025certainly}, and
its absence has been noted in the vision domain \cite{valdenegro2021find}. Recent efforts have produced a range of uncertainty scores for 3D reconstruction (see \autoref{sec:related}), often motivated by particular sources of error (\eg~occlusions \cite{kulhanek2024wildgaussians}) or specific tasks (\eg~active view selection \cite{jiang2024fisherrf}). While offering diverse perspectives, scores may vary in their suitability for downstream applications, need not share a common predictive interpretation, and may themselves be unreliable, \eg~due to model overconfidence \cite{ovadia2019can, kompa2021empirical, deng2026calibration}.

\begin{figure*}[t]
  \centering
  \includegraphics[width=0.95\textwidth]{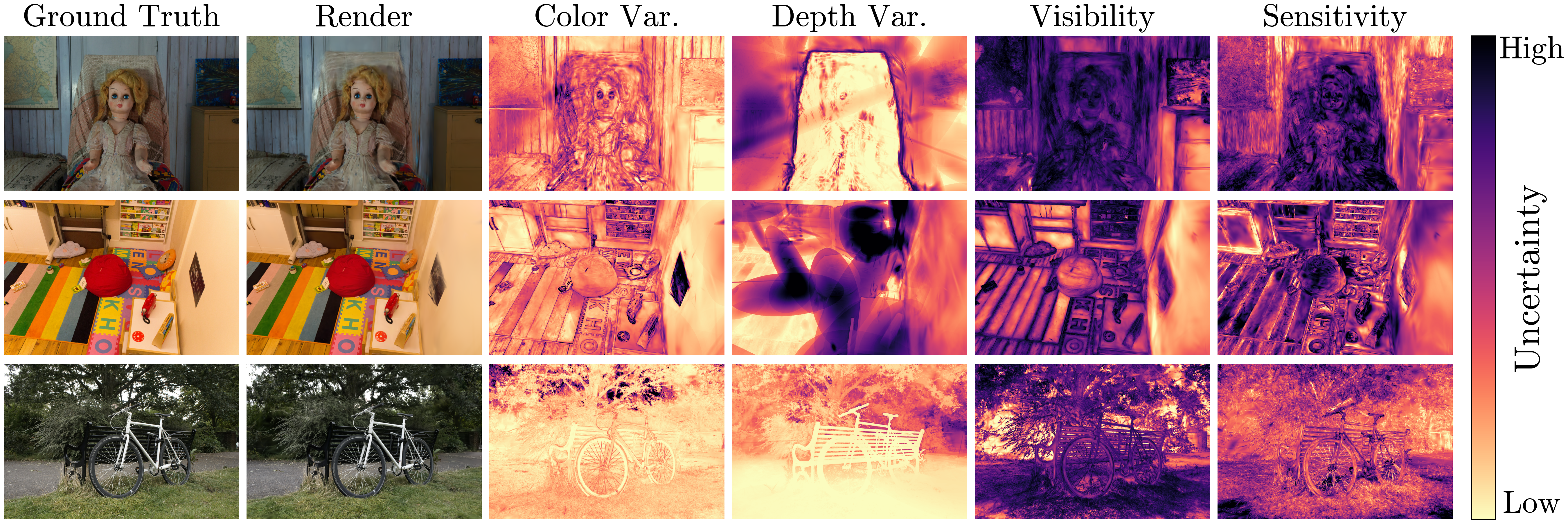}
  \caption{
  \textbf{Qualitative examples of uncertainty maps.} \emph{From left to right:} For three scenes, we show the ground-truth view, the corresponding 3D-GS rendering, and calibrated uncertainty maps obtained from four different pixel-wise scores $u(\vp)$ plugged into our conformal framework (see \autoref{subsec:exp-unc-maps}), highlighting different ambiguities in the reconstruction depending on each score's design and intended purpose. 
  }
  \label{fig:main-uncertainty-maps}
\end{figure*}

We address these concerns by proposing \emph{conformal prediction} (CP)
\cite{shafer2008tutorial, angelopoulos2024theoretical} as a flexible and unifying calibration framework for the task. Operating \emph{post-hoc} on the reconstruction, the framework accepts different upstream uncertainty scores and calibrates them against held-out observations in the predictive image space. The resulting \emph{calibrated} scores can be used to quantify uncertainty in novel views with finite-sample, distribution-free coverage guarantees (see \autoref{sec:background}), and drive uncertainty-based decisions in downstream tasks with error control. In this way, CP can complement existing uncertainty methods: the choice of score influences the spatial distribution and informativeness of uncertainty, while data-driven calibration provides a predictive interpretation and adherence to user-specified requirements.

We instantiate this framework for 3D-GS and evaluate it using uncertainty maps for a variety of scores. As illustrated in \autoref{fig:main-uncertainty-maps}, different scores highlight different aspects of a reconstruction and may therefore be suitable for different downstream tasks, which we explore. Our experimental results suggest conformal prediction offers a viable unifying approach for uncertainty estimation in 3D reconstruction. In summary, our core contributions are:
\begin{itemize}[leftmargin=13pt]
    \item We formulate a flexible conformal prediction framework for 3D-GS, accommodating diverse uncertainty scores and providing probabilistic coverage guarantees (\autoref{sec:methods});
    \item We illustrate its general-purpose nature through user-facing uncertainty maps (\autoref{subsec:exp-unc-maps}) and applications in active view selection (\autoref{subsec:exp-active-view}) and free-space assertion (\autoref{subsec:exp-free-space});
    
    \item We further explore the extended notion of \emph{conformal risk control} \cite{angelopoulos2022conformal} for model pruning, calibrating the pruning decision to a user-specified tolerance on visual fidelity, and operating directly on the 3D representation (\autoref{subsec:exp-pruning-control}).
\end{itemize}

\section{Background}
\label{sec:background}

Next, we provide background on 3D-GS, conformal prediction, and risk control. For notation, matrices $\mM$, vectors $\vv$ and scalars $s$ are distinguished by case and bolding.

\paragraph{3D Reconstruction via Gaussian Splatting.} 3D-GS represents an object or scene explicitly using a finite set of 3D
Gaussian primitives \cite{kerbl20233d}. The spatial footprint of the $k$-th primitive is governed by its Gaussian kernel ${\mathcal{G}_k(\vx; \vmu_k, \vSigma_k) = \exp(-\frac{1}{2} (\vx - \vmu_k)^{\top} \vSigma_k^{-1} (\vx - \vmu_k))}$, where $\vx \in \mathbb{R}^3$ is a spatial position, $\vmu_k$ is the primitive's center, and its covariance $\vSigma_k$ is decomposed into scale and rotation components $(\vs_k, \vr_k)$. The primitive's visual properties are described by its opacity $o_k \in [0,1]$ and view-dependent color encoding $\vc_k$, represented using spherical harmonic coefficients \cite{muller2006spherical}. The learnable parameters of each primitive are
thus grouped as $(\vmu_k, \vs_k, \vr_k, o_k, \vc_k)$. All primitives are
jointly optimized over a set of training views using a photometric loss
\cite{kerbl20233d}, yielding the 3D reconstruction.

\paragraph{Image view synthesis with 3D-GS.} To render a (novel) camera view $v \in \mathcal{V}$, the camera's world-to-image transform $\pi_v: \mathbb{R}^3 \rightarrow \mathbb{R}^2$ first `splats' each observed 3D primitive onto the 2D image plane, generating an elliptical Gaussian footprint $\mathcal{G}^{\pi}_k(\vp; \vmu^{\pi}_k, \vSigma^{\pi}_k)$ at pixel location $\vp \in \mathbb{R}^2$ \cite{zwicker2001ewa}. The projected primitives are sorted front-to-back by depth, and combining their color $\vc_k$ and opacity $o_k$ yields each pixel's final color value $\hat{\vc}(\vp)$. Denoting by $\mathcal{K}(\vp)$ the set of primitives affecting $\vp$, the rendered RGB color $\hat{\vc}(\vp) \in \mathcal{C}$ (where $\mathcal{C} \subseteq [0, 255]^3$) is computed as the weighted combination
\begin{equation}
    \hat{\vc}(\vp) = \sum_{k \in \mathcal{K}(\vp)} \vc_k \cdot w_k = \sum_{k \in \mathcal{K}(\vp)} \vc_k \cdot \alpha_k(\vp) \cdot \prod_{j<k} (1 - \alpha_j(\vp)),
\label{eq:s2-color-blending}
\end{equation}
where indices follow the front-to-back order and $\alpha_k(\vp) = o_k \cdot \mathcal{G}^{\pi}_k(\vp; \vmu^{\pi}_k, \vSigma^{\pi}_k)$. The term $\alpha_k(\vp)$ encodes the opacity of the $k$-th projected primitive at $\vp$, while the product term accounts for \emph{transmittance}, the remaining light penetration after passing through preceding primitives. Since 3D ground truths are often unavailable or costly to obtain, $\hat{\vc}(\vp)$ tends to capture the quality associated with the learned reconstruction. This is measured by comparing rendered color $\hat{\vc}(\vp)$ to ground-truth color $\vc(\vp)$ on available (hold-out) views, aggregated into image-based metrics such as PSNR or SSIM.

\paragraph{Conformal prediction.} Conformal prediction is a framework for predictive uncertainty quantification that extends point estimates into prediction sets or intervals \cite{shafer2008tutorial, angelopoulos2024theoretical}. We consider the standard setting of \emph{split conformal prediction}, which calibrates using a separate held-out dataset $\mathcal{D}_{\text{cal}}$ \cite{papadopoulos2007conformal}. In our setting this corresponds to a collection of ground-truth views, whose pixel location and color pair $(\vp, \vc(\vp))$ act as effective samples. We comment on this design choice in \autoref{sec:methods}, and accordingly write $\mathcal{D}_{\text{cal}} = \{(\vp_i, \vc(\vp_i))\}_{i=1}^n$ for a calibration set of size $n$. 

As summarized in \autoref{algo:split-cp}, a scoring function first measures disagreement between prediction and ground truth color for each sample, yielding calibration scores\footnote{In a simple regression setting this may be the standard residual $s(\vc(\vp), \hat{\vc}(\vp)) = |\vc(\vp) - \hat{\vc}(\vp)|$.}. A sample-corrected threshold $\mathcal{Q}_{1-\epsilon}$ is then computed for a user-specified miscoverage level $\epsilon \in (0,1)$. For a new
pixel $\vp_{n+1}$, a prediction set $\mathcal{I}(\vp_{n+1})$ is obtained by including all candidate values whose scores do not exceed the threshold, and are hence deemed plausible under the data. The size of the set dictates the associated uncertainty of the prediction $\hat{\vc}(\vp_{n+1})$, where a larger set is interpreted as larger uncertainty. Under the key condition on \emph{exchangeability} of $\mathcal{D}_{\text{cal}}$ and $(\vp_{n+1}, \vc(\vp_{n+1}))$---a relaxed \emph{i.i.d.} assumption suggesting permutation invariance of the data---a probabilistic guarantee on coverage of the true value $\vc(\vp_{n+1})$ by the prediction set is given as
\begin{equation}
    \mathbb{P}(\vc(\vp_{n+1}) \in \mathcal{I}(\vp_{n+1})) \geq 1 - \epsilon,
\label{eq:s2-conformal-coverage}
\end{equation}
where a typical $\epsilon=0.1$ implies $(1-\epsilon) = 0.9$ or $90\%$ coverage. The guarantee is inherently \emph{marginal} as it averages coverage across calibration and test samples, and it can fail under violations on exchangeability, such as strong distribution shifts \cite{barber2023conformal}. Yet, its validity follows from simple permutation arguments, meaning no parametric or asymptotic assumptions on the data are needed. Similarly, application does not rely on access to prediction internals (\eg, the underlying model or representation) since a mere estimate $\hat{\vc}(\vp_{n+1})$ suffices for set construction, permitting flexible, \emph{post-hoc} uncertainty estimation. We describe our particular score design in \autoref{sec:methods}, and refer to \citet{angelopoulos2024theoretical} for technical proofs and conditions.

    
    
    

    
    
    

\begin{algorithm}[t]
\caption{Split Conformal Prediction (pixel-level)}
\label{algo:split-cp}
\begin{algorithmic}[1]
    \State \textbf{Input:} Learned 3D reconstruction, calibration set $\mathcal{D}_{\mathrm{cal}} = \{(\vp_i, \vc(\vp_i))\}_{i=1}^{n}$, test sample $\vp_{n+1}$, miscoverage rate $\epsilon \in (0,1)$.
    
    \State \textbf{Procedure:} Define a scoring function $s: \mathcal{C} \times \mathcal{C} \rightarrow \mathbb{R}$ and apply it to $\mathcal{D}_{\mathrm{cal}}$, yielding calibration scores $s_i = s(\vc(\vp_i), \hat{\vc}(\vp_i))$ for $i = 1,\ldots,n$. 

    \State Compute the threshold $\mathcal{Q}_{1-\epsilon}$ as the $\lceil (n+1)(1-\epsilon)\rceil/n$-th empirical quantile of $\{s_1, \ldots, s_n\}$.
    
    
    \State \textbf{Output:} For test sample $\vp_{n+1}$ return the prediction set $\mathcal{I}(\vp_{n+1}) = \{\vc \in \mathcal{C}: s(\vc, \hat{\vc}(\vp_{n+1})) \leq \mathcal{Q}_{1-\epsilon}\}$.
\end{algorithmic}
\end{algorithm}

\paragraph{Conformal risk control.} Conformal risk control (CRC) extends conformal calibration from miscoverage to more general bounded and monotone loss functionals $\ell$ \cite{angelopoulos2022conformal}. Using similar permutation arguments, CRC ensures the guarantee
\begin{equation}
\mathbb{E}[\ell(\vc(\vp_{n+1}), \mathcal{I}(\vp_{n+1}))] \leq \epsilon,
\label{eq:s2-conformal-risk-control}
\end{equation}
so that the expected loss is controlled at rate $\epsilon$. \autoref{eq:s2-conformal-risk-control} is also marginal as it holds \emph{in expectation} across data, and benefits from the same advantages as CP. Conformal coverage is recovered by observing the miscoverage loss $\ell(\vc(\vp_{n+1}), \mathcal{I}(\vp_{n+1})) = \mathds{1}\{\vc(\vp_{n+1}) \notin \mathcal{I}(\vp_{n+1})\}$, in which case \autoref{eq:s2-conformal-risk-control} reduces to $\mathbb{P}(\vc(\vp_{n+1}) \notin \mathcal{I}(\vp_{n+1})) \leq \epsilon$. More generally, CRC need not be tied to a literal prediction set and can be used to calibrate any suitable threshold-based decision rule. We employ this perspective in \autoref{subsec:exp-pruning-control} to control a visual fidelity loss under model pruning. CRC also connects to broader distribution-free risk control frameworks \cite{angelopoulos2025learn, bates2021distribution}, and recent work has relaxed some of its monotonicity requirements \cite{angelopoulos2026conformal}.

\section{Related Work}
\label{sec:related}


\paragraph{Uncertainty modeling in 3D-GS and 3D-NeRF.} Uncertainty quantification in 3D reconstruction has gained increasing attention alongside the success of 3D-GS and 3D-NeRF. In 3D-GS, several works leverage the Gaussian primitive parameterization to develop Bayesian
formulations with 3D priors and variational inference \cite{aira2025modeling, li2024variational, wilson2025modeling}. More approaches adopt custom uncertainty modeling that is injected into the optimization objective itself, including through self-ensembling under perturbations \cite{zhao2025self}, stochastic manifold modeling \cite{lyu2024manifold}, additional geometric variables \cite{tan2025uncertainty, han2025view}, or external representations \cite{kulhanek2024wildgaussians}.

A more \emph{post-hoc} perspective is taken by \citet{gottwald2025primu}, who train a pixel-wise regressor from view-based uncertainty scores, and \citet{galappaththige2026predictive}, who formulate predictive uncertainty as a Bayesian-regularized least squares problem. \citet{jiang2024fisherrf} and \citet{hanson2025pup} instead exploit second-order sensitivities of trained reconstructions for downstream tasks. For feedforward 3D-GS, \citet{deng2026calibration} study native properties of model confidence and find evidence of overconfidence, prompting a need for calibration. Uncertainty in 3D-NeRF has similarly been studied mostly through Bayesian \cite{goli2024bayes, pan2022activenerf, shen2021stochastic, hoffman2023probnerf} and task-specific modeling \cite{ren2024nerf, sabour2023robustnerf, martin2021nerf, shen2024estimating, shen2022conditional}, with \citet{sunderhauf2023density} and \citet{klasson2024sources} standing out as predictive ensembling methods.

Overall, prior work is often motivated by particular sources of error or downstream objectives, such as active view selection \cite{lyu2024manifold, jiang2024fisherrf, sunderhauf2023density, shen2024estimating, pan2022activenerf} or mitigation of reconstruction artifacts \cite{kulhanek2024wildgaussians, tan2025uncertainty, li2024variational, ren2024nerf, sabour2023robustnerf}, and rarely aims at unifying complementary notions under one scaffold. More broadly, uncertainty has also been studied in related settings such as 3D-GS for navigation \cite{gao2026uncertainty, lu2025toward, hu2024cg}, dynamic motion and 4D reconstruction \cite{guo2026uncertainty, kim20244d, kim2026gp}, and generation \cite{bose2025uncertainty}.

\begin{figure*}[t]
  \centering
  \includegraphics[width=1.0\textwidth]{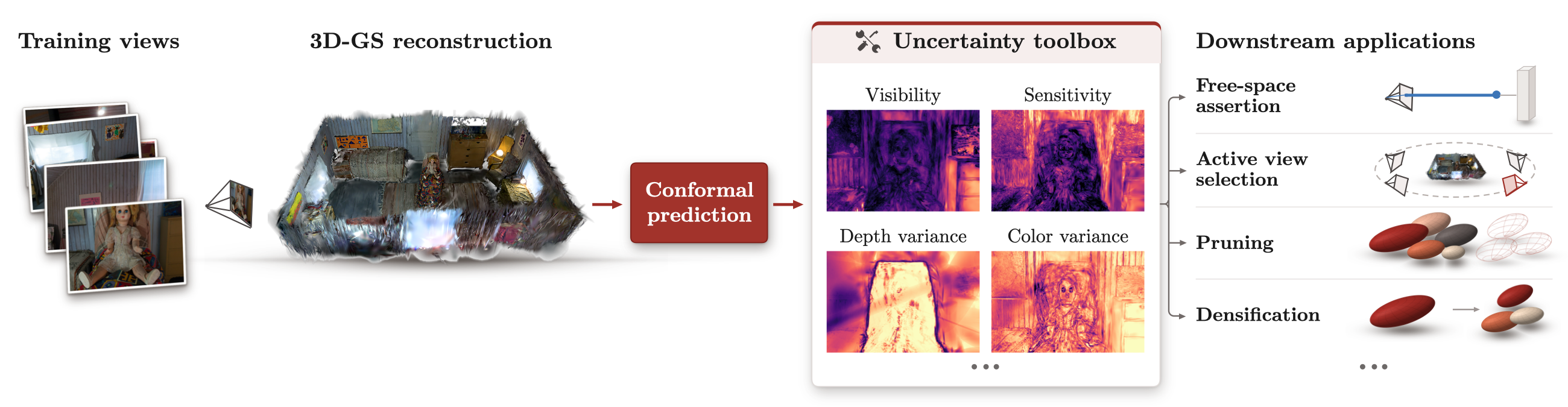}
  \caption{
  \textbf{Conceptual overview.} A set of 2D input views is used to learn a 3D reconstruction via Gaussian Splatting. Conformal prediction then provides a \emph{post-hoc} and flexible framework to obtain various calibrated per-pixel uncertainty scores on novel rendered views. Obtained conformal uncertainty information can subsequently be used to effectively support different downstream applications.
  }
  \label{fig:main-conceptual-overview}
\end{figure*}

\paragraph{Conformal prediction in vision tasks.} Conformal prediction and risk control have seen substantial use in image-based classification and regression, including image segmentation \cite{lambert2024robust, blot2025automatically, teneggi2025conformal, elyassirad2025conseg, mossina2024conformal}, object detection \cite{hulsman2025conformal, de2022object, timans2024adaptive}, and inverse imaging and reconstruction \cite{angelopoulos2022image, kutiel2023conformal, belhasin2023principal, narnhofer2024posterior, xu2023conformal}. A related line of work applies conformal methods to visual odometry, trajectory planning, and tracking from image sequences or bird's-eye views \cite{stutts2023lightweight, muthalicpmpc, luo2022cpmpc, lindemann2023cpmpc, su2024cptracking}, while other works construct semantic prediction sets for generated images \cite{teneggi2023trust, sankaranarayanan2022semantic}. 

In 3D vision, \citet{yang2023cpkeypoint} pioneered conformal prediction sets for detected keypoints and estimated poses, with subsequent applications to satellites \cite{wang2025satellite}, human motion
\cite{zhang2025champ, zhang2025cups}, and generic objects \cite{yang2023cpkeypoint, wang2025deterministic}. However, conformal sets form only one component within a larger pipeline (\eg~followed by PnP optimization stages), and do not operate on global 3D representations such as those learned by 3D-GS. Other applications include CP for 3D mesh assignments \cite{heyrani2024meshpointnet} and 3D object detection \cite{stutts2024mutual}. 


\section{Conformal Prediction for Gaussian Splatting}
\label{sec:methods}

We now present our conformal uncertainty calibration framework for 3D-GS, including its score and interval design, coverage guarantees, and outlined applications.

\begin{figure*}[t]
  \centering
  \includegraphics[width=0.83\textwidth]{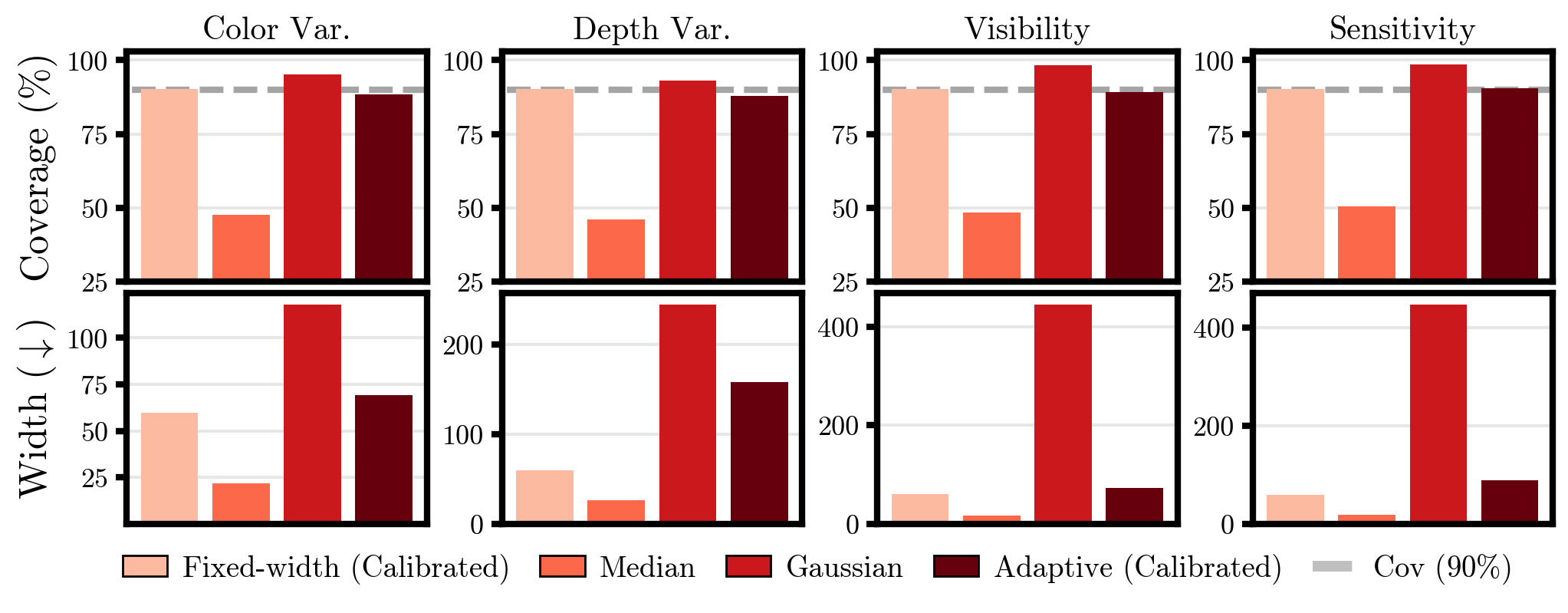}
  \caption{
  \textbf{Conformal coverage and interval widths.} For each calibrated uncertainty score $u(\vp)$ (\autoref{subsec:exp-unc-maps}) we verify that empirical coverage matches the target rate $(1-\epsilon) = 90\%$ while maintaining informative widths. By contrast, an uncalibrated median baseline undercovers, whereas Gaussian-based intervals substantially inflate widths. Results are averaged over all 19 scenes and 10 resampling trials.
  }
  \label{fig:main-coverage-width}
\end{figure*}

\paragraph{Conformal prediction as a pragmatic solution.} Uncertainty in 3D reconstruction can arise from many sources, including occlusions and sparse observations, non-identifiability of the representation, optimization instability, model misspecification, and sensor noise. Moreover, the separation into \emph{epistemic} (\ie, reducible) and \emph{aleatoric} (\ie, irreducible) components can be highly model-dependent and empirically ambiguous \cite{der2009aleatory, mucsanyi2024benchmarking, valdenegro2022deeper}. Yet, existing methods tend to offer perspectives on isolated sources, and may include analyses that make epistemic or aleatoric interpretations explicit
\cite{lyu2024manifold, goli2024bayes, aira2025modeling, ren2024nerf,
sunderhauf2023density}. Instead, conformal prediction takes a pragmatic perspective by quantifying \emph{predictive} uncertainty directly in the output space of rendered views, regardless of its upstream origin. We align with \citet{klasson2024sources} on this view, who likewise emphasize predictive uncertainty arising from multiple sources. At the same time, CP is not merely a flexible calibration layer that turns diverse model-derived uncertainty scores into prediction sets, but through \autoref{eq:s2-conformal-coverage} and \autoref{eq:s2-conformal-risk-control} also attaches finite-sample guarantees rooted directly in ground-truth observations (\autoref{fig:main-conceptual-overview}).

\begin{figure*}[t]
\centering
\begin{minipage}[c]{0.48\linewidth}
    \centering
    \includegraphics[width=\linewidth]{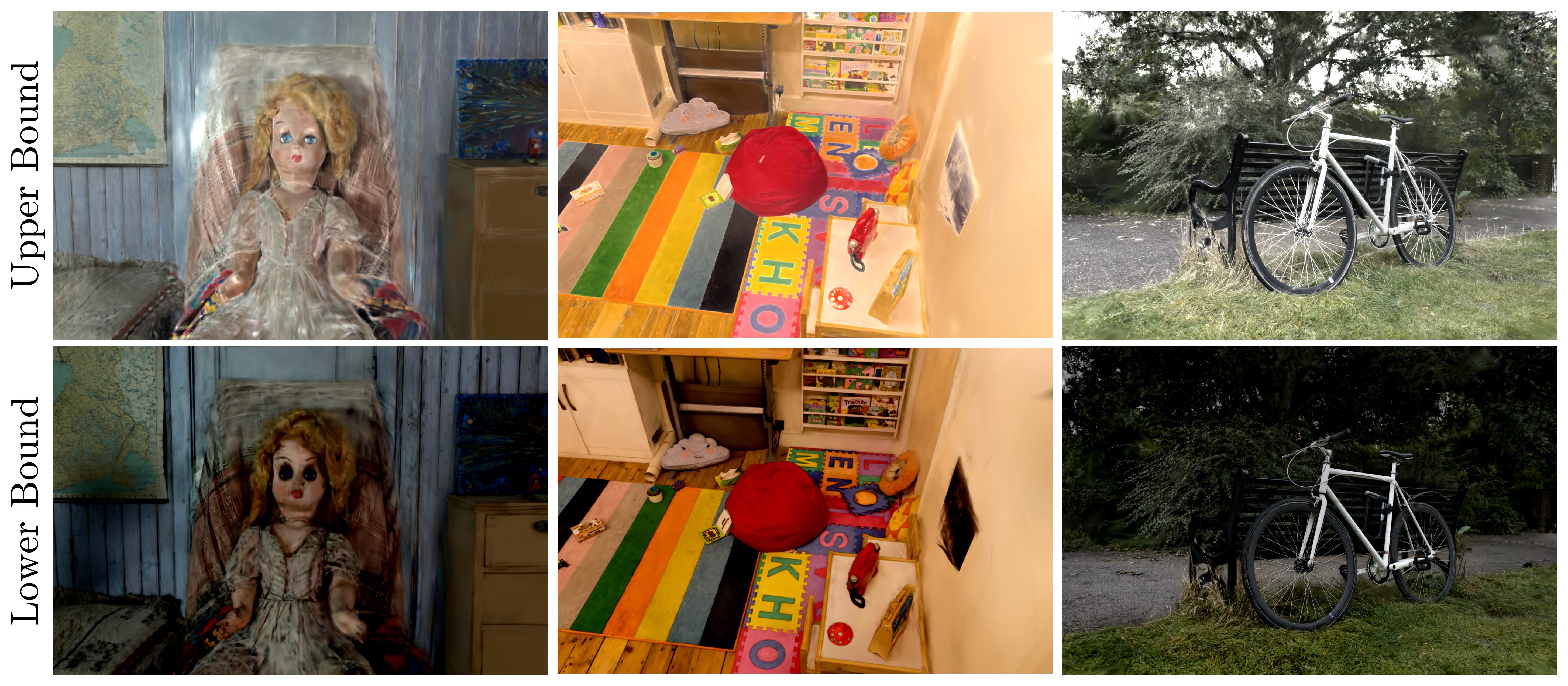}
\end{minipage}
\hfill
\begin{minipage}[c]{0.50\linewidth}
    \centering
    \small
    \renewcommand{\arraystretch}{1.0}
    \setlength{\tabcolsep}{4pt}
    \begin{tabular}{lcccc}
    \toprule
    \textbf{Method} & \textbf{AUSE ($\downarrow$)} & \textbf{$\rho$ ($\uparrow$)} & \textbf{Width ($\downarrow$)} & \textbf{Cov (}90\%\textbf{)}  \\
    \midrule
    FisherRF \cite{jiang2024fisherrf} & 0.756 & -0.109 & 103.6 & 0.911 \\
    Manifold$^\dagger$ \cite{lyu2024manifold} & 0.477 & 0.170 & 207.5 & 0.911 \\
    var3DGS$^\dagger$ \cite{li2024variational} & 0.503 & 0.206 & 133.9 & 0.897 \\
    PRIMU \cite{gottwald2025primu} & 0.414 & 0.198 & 78.6 & 0.895 \\
    PRIMU* \cite{gottwald2025primu} & 0.421 & 0.210 & 77.7 & 0.893   \\
    3DGS-U \cite{galappaththige2026predictive} & 0.374 & 0.320 & 93.8 & 0.908  \\
    \textbf{Conformal 3D-GS} & \textbf{0.320} & \textbf{0.320} & \textbf{63.3} & 0.884 \\
    \bottomrule
    \end{tabular}
\end{minipage}
\caption{
\textbf{Semantic intervals and uncertainty comparison.} \emph{Left:} Rendered conformal interval endpoints based on color variance $u_{\text{C}}(\vp)$ resemble semantic bounds on image brightness, and appear most pronounced in finer-grained details. \emph{Right:} A comparison with other uncertainty methods, also evaluated after conformal calibration, shows strong alignment of conformal uncertainty using $u_{\text{C}}(\vp)$ with reconstruction error. Results are for MipNeRF360, methods marked $^{\dagger}$ employ native training schedules rather than a fixed reconstruction.}
\label{fig:main-unc-semantic-comp}
\end{figure*}

\paragraph{Conformal score and interval design.} A central design choice is the scoring function $s$ used in the conformal procedure of \autoref{sec:background}. In our setting, \autoref{eq:s2-color-blending} estimates a real-valued RGB color for each pixel $\vp$ (restricted to the domain $\mathcal{C} \subseteq [0,255]^3$), hence regression disagreement can be measured naturally through residuals \cite{angelopoulos2024theoretical}. To also incorporate uncertainty information  we introduce \emph{normalized} residual scores of the form $s(\vc(\vp), \hat{\vc}(\vp)) = \vr(\vp)/u(\vp)$, where $u(\vp) \in (0,1]$ denotes a raw, uncalibrated pixel-wise uncertainty score, normalized to the unit interval. The elementwise RGB residual vector is given by $\vr(\vp) = |\vc(\vp) - \hat{\vc}(\vp)| = (r_{\text{R}}(\vp), r_{\text{G}}(\vp), r_{\text{B}}(\vp)) \in \mathbb{R}^3$. Conformalizing each channel separately can compound pixel-level miscoverage unless multiplicity corrections are applied \cite{timans2025max}. We therefore reduce channelwise residuals to a pixel-level scalar using the $\ell_{\infty}$-norm, yielding
\vspace{-2mm}
\begin{equation}
\begin{split}
    s(\vc(\vp), \hat{\vc}(\vp)) = \frac{r(\vp)}{u(\vp)},
\end{split}
\label{eq:s4-conformal-score-max}
\end{equation}
where $r(\vp) = \lVert \vr(\vp) \rVert_{\infty} = \max \{r_{\text{R}}(\vp), r_{\text{G}}(\vp), r_{\text{B}}(\vp)\}$. The corresponding prediction set for a new pixel $\vp_{n+1}$ is then given by the set construction ${\mathcal{I}(\vp_{n+1}) = \{\vc \in \mathcal{C}: \lVert \vc - \hat{\vc}(\vp_{n+1}) \rVert_{\infty} \leq u(\vp_{n+1}) \cdot \mathcal{Q}_{1-\epsilon}\}}$, or, equivalently, expressed as the channelwise interval
\begin{equation}
\begin{split}
    \mathcal{I}(\vp_{n+1}) = [&\hat{\vc}(\vp_{n+1}) - u(\vp_{n+1}) \cdot \mathcal{Q}_{1-\epsilon}, \\ 
    &\hat{\vc}(\vp_{n+1}) + u(\vp_{n+1}) \cdot \mathcal{Q}_{1-\epsilon}]
\end{split}
\label{eq:s4-conformal-interval}
\end{equation}
of width $2 \cdot u(\vp_{n+1}) \cdot \mathcal{Q}_{1-\epsilon}$. Thus, $u(\vp_{n+1})$ acts as an adaptive rescaling factor that modulates interval size at test time, without requiring access to labels \cite{kato2023review}. Its exact definition is
left open to accommodate different uncertainty notions or downstream objectives. As illustrated in \autoref{fig:main-uncertainty-maps}, different choices yield qualitatively different uncertainty maps, and in \autoref{sec:exp} we study scores based on color and depth variance, per-primitive visibility, and loss sensitivity. This adaptivity is what makes informative uncertainty maps possible in the first place, since else every pixel admits a fixed-width interval of size $2 \cdot \mathcal{Q}_{1-\epsilon}$. Moreover, the $\ell_{\infty}$-based construction admits a geometric interpretation as a pixel-wise RGB prediction `cube', whose semantically interpretable bounds can be visualized directly on a rendered view (see \autoref{fig:main-unc-semantic-comp}).

\paragraph{Coverage guarantees.} By construction, the conformal quantile $\mathcal{Q}_{1-\epsilon}$ is calibrated with respect to worst-case channel residuals through the $\ell_{\infty}$-norm. As a result, target coverage $(1 - \epsilon)$ holds not only for each individual RGB channel, but jointly across channels, allowing statements about the full pixel color. Concretely, \autoref{eq:s2-conformal-coverage} can be read as: \emph{``Marginally over pixels, a pixel’s true RGB color lies within the conformal prediction interval (\autoref{eq:s4-conformal-interval}) with probability at least $(1-\epsilon)$''}. We assess this property empirically through test-set coverage (\autoref{fig:main-coverage-width}). The $\ell_{\infty}$-norm can, however, be conservative when residual distributions differ substantially across channels. More elaborate corrections for multivariate CP exist \cite{dheur2025unified, timans2025max}, which we do not consider here. 

We also note that several sample definitions are possible in our setting (see \autoref{app:exp-details-conformal-uq}). We use individual pixels $\vp$, since this naturally matches the pixel-wise rendering process in \autoref{eq:s2-color-blending}, provides high sample resolution, and supports the interpretable color guarantee from above. Finally, because each reconstruction is specific to a scene, calibration is performed per scene and generally needs to be repeated for new scenes. In practice, recalibration is efficient through CP's simple residual and quantile computations (see \autoref{app:computational-cost}).

\paragraph{Downstream applications of conformal uncertainty.} Conformal calibration directly yields uncertainty maps as an informative user-facing diagnostic (\autoref{subsec:exp-unc-maps}), and can support a range of downstream tasks (\autoref{fig:main-conceptual-overview}). Building on this, we study \emph{(i)} active view selection, using conformal width to guide the
acquisition of views and progressively improve a sparse reconstruction (\autoref{subsec:exp-active-view}); \emph{(ii)} free-space assertion, using a calibrated lower bound on depth to safely determine free space, \eg~relevant to trajectory planning (\autoref{subsec:exp-free-space}); and \emph{(iii)} conformal risk control for pruning primitives while controlling the expected loss in visual fidelity (\autoref{subsec:exp-pruning-control}). 

Each application illustrates a different use of the framework benefiting either efficiency, safety, or quality control. We stress that our aim is not to uniformly outperform specialized methods for these tasks (\eg~\citep{wilson2025pop, chen2025activegamer, chen2024catnips, chen2025splat, fan2024lightgaussian, niedermayr2024compressed}), but to demonstrate the utility of a principled and flexible calibration framework across them when uncertainty estimation itself is a key desideratum.



\section{Experiments}
\label{sec:exp}



We now empirically evaluate our conformal framework for 3D-GS, describing the shared experimental design and metrics, and presenting task-specific evaluations and results. Additional details and results are found in \autoref{app:exp-details} and \autoref{app:exp-results}, including further experiments on feedforward model ranking (\autoref{app:exp-details-model-selection}) and uncertainty-guided densification (\autoref{app:exp-details-densify-sparse}).

\paragraph{Data and model design.} Our main experiments cover 19 comprehensive scenes across three datasets, with a balanced mix of indoor and outdoor environments. These include MipNeRF360 \cite{barron2022mipnerf360}, with four indoor and five outdoor scenes; five scenes from Tanks \& Temples (T\&T) \cite{Knapitsch2017} (\emph{meetingroom, train, truck, family, horse}); and five indoor scenes from Deep Blending (DB) \cite{DeepBlending2018} (\emph{playroom, library, drjohnson, creepyattic, bedroom}). For each scene, available ground-truth views are split into training (70\%), calibration (10\%), and test data (20\%, for evaluation) using a fixed ratio. Gaussian primitives are initialized via COLMAP \cite{schoenberger2016sfm}, and scene reconstruction uses the original 3D-GS implementation of \citet{kerbl20233d}, with task-specific modifications where needed. 

\paragraph{Evaluation metrics.} We evaluate conformal uncertainty using two primary metrics \cite{shafer2008tutorial, angelopoulos2024theoretical}: pixel-wise \emph{empirical coverage} (Cov), which verifies the nominal guarantee in \autoref{eq:s2-conformal-coverage}, and \emph{prediction interval width} (Width), which measures the efficiency of the intervals in \autoref{eq:s4-conformal-interval}. Smaller intervals at comparable coverage indicate a more informative predictive uncertainty. Following related work \cite{gottwald2025primu, klasson2024sources, li2024variational, aira2025modeling} we also report \emph{Pearson correlation} ($\rho$) and the \emph{area under the sparsification error} (AUSE) \cite{Ilg_2018_ECCV} to quantify the alignment between uncertainty and pixel-wise $\ell_1$ reconstruction error. Correlation $\rho \in [-1, 1]$ measures linear association with residuals, while lower AUSE indicates closer agreement between uncertainty-based and oracle error-based pixel rankings. Reconstruction quality is measured using standard image-based metrics PSNR, SSIM \cite{wang2004image}, and LPIPS \cite{zhang2018unreasonable}.


\subsection{Uncertainty Scores and Maps}
\label{subsec:exp-unc-maps}

We consider four complementary uncertainty scores, reflecting both 2D- and 3D-intrinsic properties of the reconstruction. Each is mapped to a per-pixel scalar $u(\vp) \in (0,1]$, serving as standardized input to conformal calibration. We summarize the scores below and provide full details in
\autoref{app:exp-details-unc-scores}.

\begin{itemize}[leftmargin=13pt]
    \item \textbf{Color variance $u_C(p)$:} We measure the contribution-weighted variance of colors $\vc_k$ across primitives, \ie~$u_{\text{C}}(\vp) = \mathrm{Var}_{w}[\vc_k]$, averaged over channels. The weights $w_k$ follow \autoref{eq:s2-color-blending}. This yields a view-dependent,
    2D-intrinsic signal directly tied to rendered appearance.
    

    \item \textbf{Depth variance} $u_{\text{D}}(\vp)$: To capture geometric variability, we measure the weighted variance of contributing primitive depths, \ie~$u_{\text{D}}(\vp) = \mathrm{Var}_{w}[z_k]$. A high score indicates primitive contributions at inconsistent depths.
    

    \item \textbf{Primitive visibility} $u_{\text{V}}(\vp)$: To measure
    support from training observations, we accumulate each primitive's contributions over pixels in training views ${v \in \mathcal{V}_{\text{train}}}$, yielding the 3D-intrinsic visibility score $\nu_k = \sum_{v \in \mathcal{V}_{\text{train}}} \sum_{\vp} \mathds{1} \{k \in \mathcal{K}(\vp)\} \cdot w_k$ \cite{gottwald2025primu, kim20244d}. We render its complement into a novel view, $u_{\text{V}}(\vp) = \texttt{render}(1-\nu_k)$, so that low primitive visibility corresponds to high uncertainty. Here,
    $\texttt{render}(x)$ informally denotes the rendering process in \autoref{eq:s2-color-blending} applied to $x$.
    
    
    \item \textbf{Primitive sensitivity} $u_{\text{S}}(\vp)$: For a 3D-intrinsic notion of how strongly a primitive affects the reconstruction loss $\mathcal{L}_{\text{train}}$, we follow \citet{hanson2025pup} and compute the Hessian-based sensitivity $\tau_k = \log \left| \nabla_k^2 \mathcal{L}_{\text{train}} \right|$ for primitive parameters. A pixel-wise score is again obtained by rendering to the view as $u_{\text{S}}(\vp) = \texttt{render}(\tau_k)$.
    
\end{itemize}

\vspace{-2mm}
\paragraph{Results.} \autoref{fig:main-uncertainty-maps} shows qualitative uncertainty maps for three scenes, with each score highlighting different reconstruction properties. Color variance emphasizes uncertain multi-Gaussian blending, especially near boundaries and thin structures, and aligns well with prediction error (\autoref{fig:main-unc-semantic-comp}). Depth variance highlights geometric ambiguity, including floaters and depth inconsistencies. Using inverse depth can further amplify foreground artifacts \cite{hu2024cg} (see \autoref{fig:app-unc-map-1}). Primitive visibility highlights regions weakly supported by training views and remains low on large surfaces and backgrounds, while sensitivity
emphasizes visually influential objects and fine details.

\autoref{fig:main-coverage-width} compares intervals obtained from the raw scores and conformal calibration. Median-scaled scores systematically undercover, while Gaussian-based scaling produces overly wide intervals (see \autoref{app:exp-details-conformal-uq}). In contrast, the conformal intervals of \autoref{eq:s4-conformal-interval} attain approximately target coverage while maintaining informative widths across scores. A fixed-width conformal baseline can be slightly tighter, but does not adapt spatially. Finally, \autoref{fig:main-unc-semantic-comp} shows resulting intervals can admit semantic interpretation and compare favorably to other uncertainty methods, including after conformal calibration.





\begin{figure*}[t]
\centering
\begin{minipage}[t]{0.44\linewidth}
    \vspace{0pt}
    \centering
    \small
    \renewcommand{\arraystretch}{1.0}
    \setlength{\tabcolsep}{4pt}
    \resizebox{\linewidth}{!}{%
    \begin{tabular}{lccc}
    \toprule
    \textbf{Method} & \textbf{PSNR ($\uparrow$)} & \textbf{SSIM ($\uparrow$)} & \textbf{LPIPS ($\downarrow$)} \\
    \midrule
    Uniform Sampling & 20.78 & 0.616 & 0.407 \\
    FisherRF \cite{jiang2024fisherrf} & 20.62 & 0.605 & 0.416 \\
    Manifold \cite{lyu2024manifold} & 21.18 & 0.625 & 0.401  \\
    PRIMU \cite{gottwald2025primu} & 21.26 & 0.633 & 0.403 \\
    3DGS-U$^\ddagger$ \cite{galappaththige2026predictive} & 21.18 & 0.631 & 0.448  \\
    POp-GS$^\dagger$  \cite{wilson2025pop} & 21.32 & 0.636 & 0.397 \\
    \textbf{Conformal 3D-GS} & \textbf{21.78} & \textbf{0.642} & \textbf{0.391} \\
    \bottomrule
    \end{tabular}%
    }
\end{minipage}
\hfill
\begin{minipage}[t]{0.5\linewidth}
    \vspace{0pt}
    \centering
    \includegraphics[width=\linewidth]{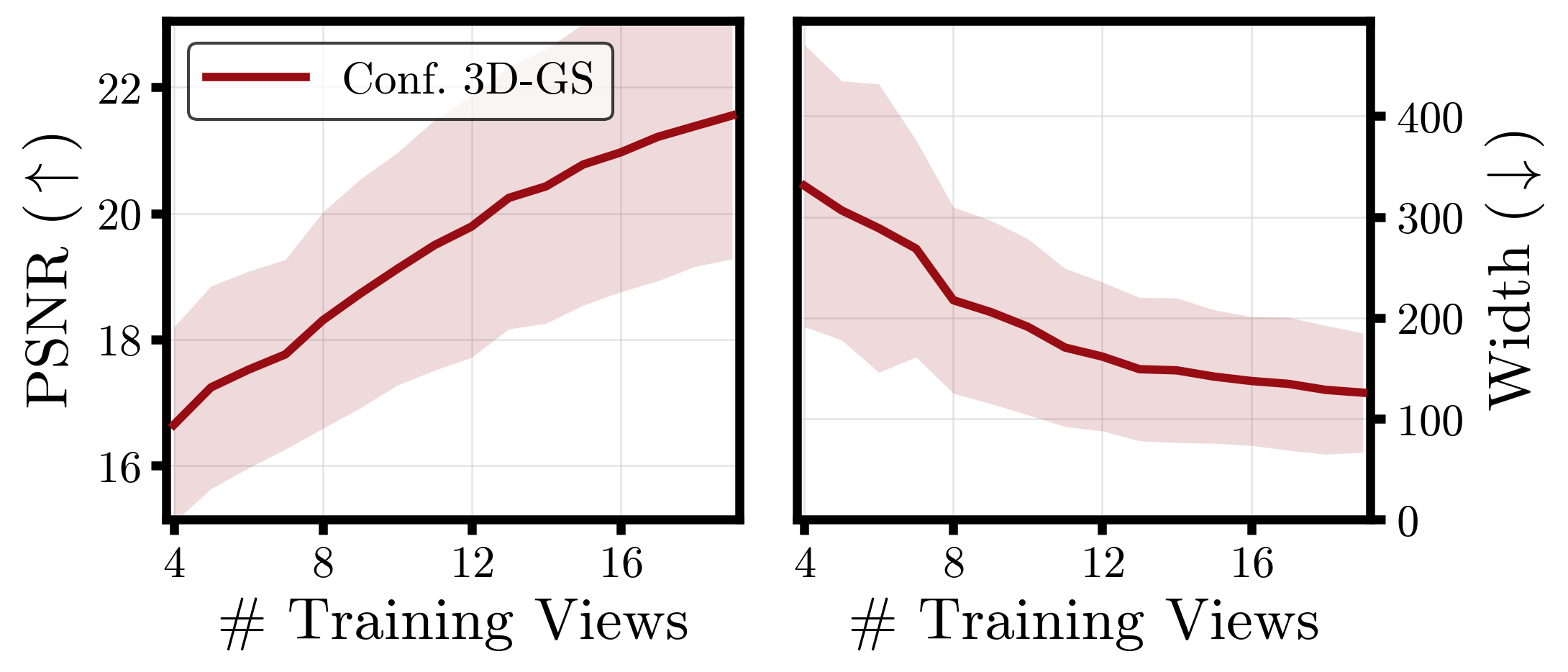}
\end{minipage}
\caption{
\textbf{Active view selection comparison and acquisition trajectory.} \emph{Left:} On MipNeRF360, selecting views by their estimated reduction in conformal interval width yields the best reconstruction quality among compared methods. $^\dagger$For POp-GS, the entry is taken from \citet{wilson2025pop}. $^\ddagger$For 3DGS-U, we implement their published view-selection rule as code is unavailable. \emph{Right:} As views are gradually added, reconstruction quality (PSNR) improves while conformal interval sizes (Width) across the training pool decrease (std over scenes).
}
\label{fig:activeview_table}
\end{figure*}

\begin{figure*}[t]
\centering
\begin{minipage}[c]{0.4\linewidth}
    \centering
    \raisebox{-8pt}[\height][\depth]{%
      \includegraphics[width=\linewidth]{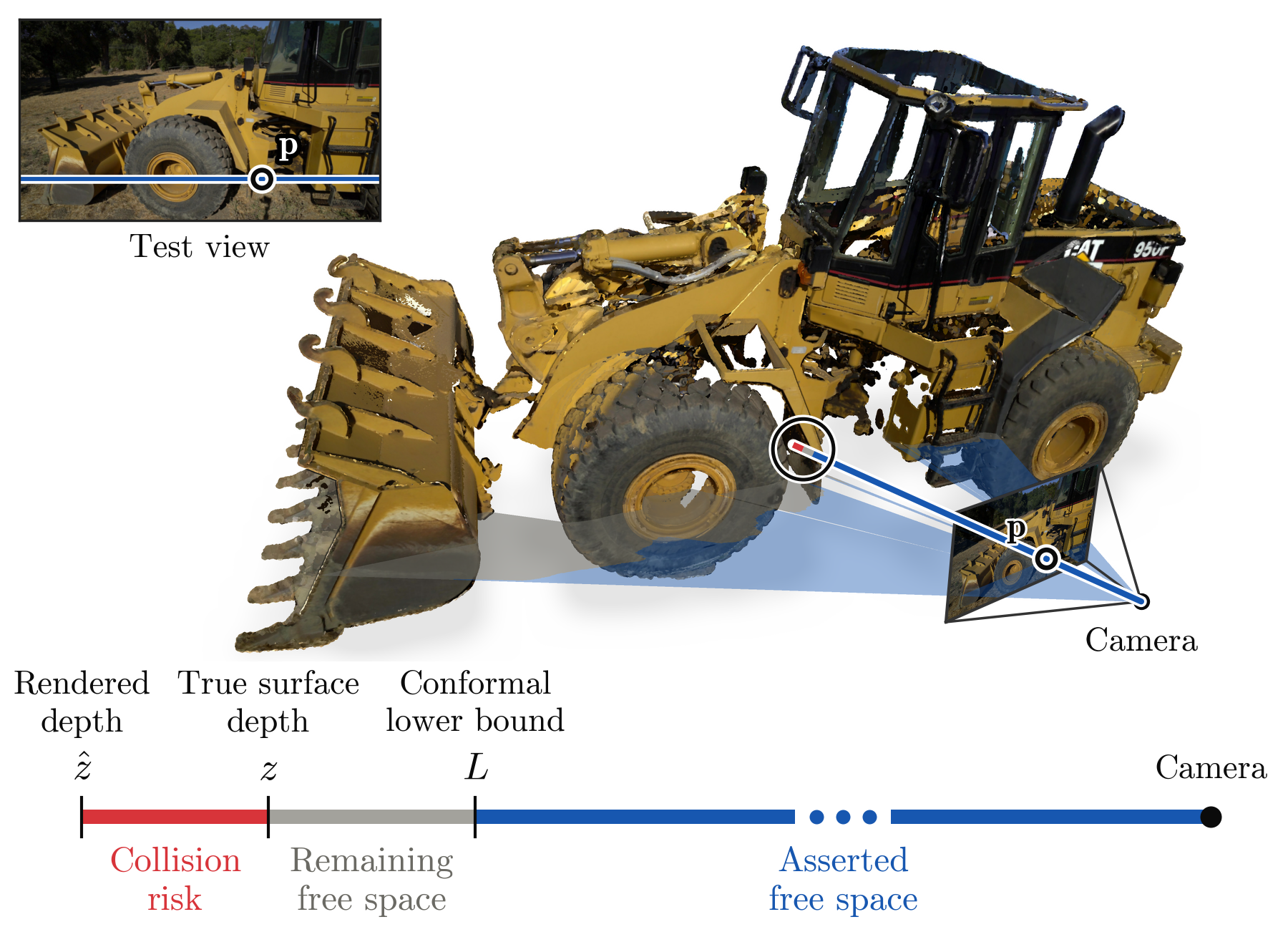}}
\end{minipage}
\hfill
\begin{minipage}[c]{0.58\linewidth}
    \centering
    \small
    \renewcommand{\arraystretch}{1.0}
    \setlength{\tabcolsep}{4pt}
      \begin{tabular}{lcccc}
    \toprule
    \textbf{Method}
    & \multicolumn{2}{c}{\textbf{T\&T}}
    & \multicolumn{2}{c}{\textbf{Replica}} \\
    \cmidrule(lr){2-3}
    \cmidrule(lr){4-5}
    & \textbf{Violation} & \textbf{Free Space}
    & \textbf{Violation} & \textbf{Free Space} \\
    & \textbf{Rate (\%)} & \textbf{(\%, $\uparrow$)}
    & \textbf{Rate (\%)} & \textbf{(\%, $\uparrow$)} \\
    \midrule
    Rendered depth $\hat{z}(\vp)$ & 10.75 & 89.4 & 14.56 & 97.5 \\
    Uncalibrated $u_{\text{D}}(\vp)$ & 4.88 & 85.4 & 0.013 & 84.8 \\
    \midrule
    FisherRF \cite{jiang2024fisherrf} & 0.94 & 40.1 & 0.96 & 93.6 \\
    WarpRF \cite{safadoust2026warprf} & 0.96 & 54.8 & 0.97 & 92.8 \\
    PRIMU \cite{gottwald2025primu} & 0.97 & 52.0 & 0.95 & 91.1 \\
    PRIMU* \cite{gottwald2025primu} & 0.98 & 53.1 & 0.98 & 91.2 \\
    var3DGS$^\dagger$ \cite{li2024variational} & 0.94 & 62.4 & 1.03 & 84.7 \\
    \textbf{Conformal 3D-GS} & 0.91 & \textbf{70.9} & 1.02 & \textbf{94.7} \\
    \bottomrule
    \end{tabular}
\end{minipage}
\caption{
\textbf{Calibrated free-space assertion.} \emph{Left:} For an example T\&T test view, we highlight a pixel and camera ray whose rendered depth illustrates the free-space assertion task. Overestimating depth can cause collision risks relative to the ground-truth surface depth (\textcolor{fsred}{red}). A conformal lower bound $L(\vp)$ safely asserts free space at a targeted violation rate (\textcolor{fsblue}{blue}), while limiting the free space left unasserted (\textcolor{fsgray}{gray}). \emph{Right:} Empirical violation rates and fractions of true free space retained on T\&T and Replica \cite{straub2019replica}. Uncalibrated rules can be either too permissive or conservative relative to the $\epsilon = 1\%$ target rate. After conformal calibration, all baselined scores yield violation rates close to $1\%$, while $u_{\text{D}}(\vp)$ retains the most free space on both datasets. $^\dagger$var3DGS uses depth from its own retrained model.
}
\label{fig:free-space-assertion}
\end{figure*}



\subsection{Active View Selection}
\label{subsec:exp-active-view}

Next, we study the use of conformal interval widths for active view selection. Following \citet{wilson2025pop} (POp-GS), we adopt a sequential next-best-view selection setup with a finite view budget. The 3D-GS model is initialized from four training views (chosen by farthest-point sampling), and novel views are iteratively selected from a candidate pool and added to the training set until reaching $|\mathcal{V}_\text{train}|=20$. After each acquisition, the reconstruction is re-optimized for a few iterations to incorporate the new view. 

Acquisition itself sees candidate views ranked by their contribution to reducing mean interval width across training and candidate views, and we select the highest-scoring one. As our uncertainty score we opt for primitive visibility $u_{\text{V}}(\vp)$, which emphasizes sparsely supported regions of the reconstruction. Since a primitive can contribute to pixels in several views, observing it in any additional view can benefit width reduction across multiple ones. The resulting criterion thus naturally discourages repeatedly sampling nearby views when they offer little further reduction (see \autoref{app:exp-details-active-view}). 

On MipNeRF360, we find that this acquisition strategy yields the best reconstruction
quality among compared baselines (\autoref{fig:activeview_table}). The displayed acquisition trajectory is consistent with our intended mechanism: as new views are added to the training pool, mean interval width consistently decreases while reconstruction quality improves.

\begin{figure*}
\centering
\includegraphics[width=0.95\textwidth]{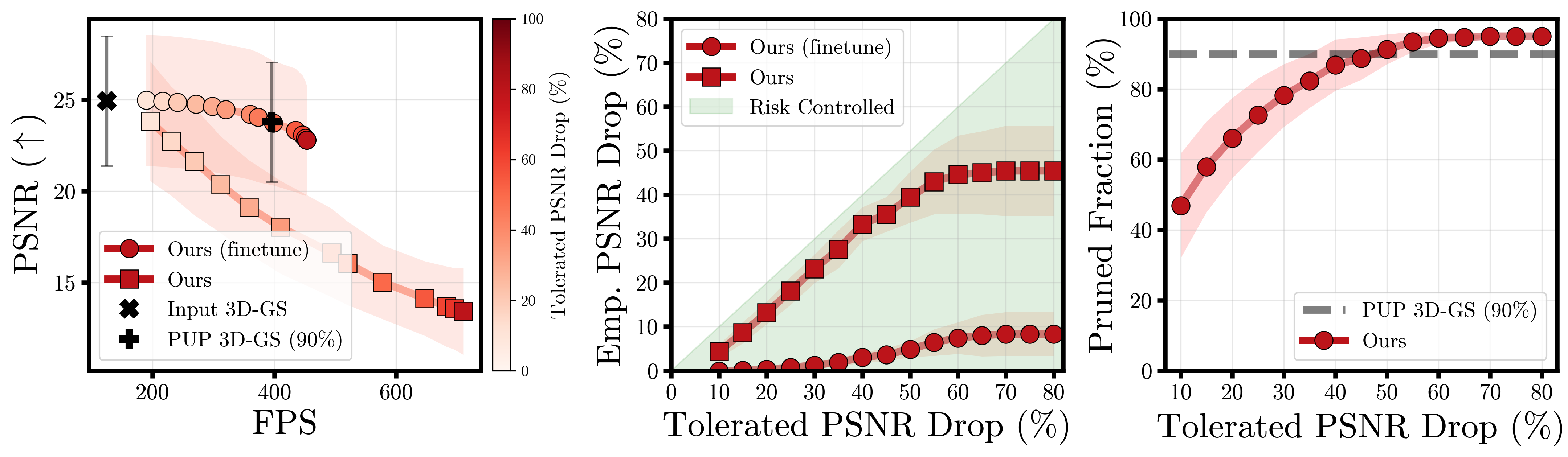}
\caption{
\textbf{Pruning with conformal risk control.} \emph{Left:} The quality--efficiency trade-off across MipNeRF360, T\&T, and DB, with the unpruned model and PUP 3D-GS as two specific operating points (std over all 19 scenes). Higher tolerances permit more efficient rendering (FPS) at a cost in PSNR. \emph{Center:} The observed PSNR drop stays below the specified tolerance, consistent with the CRC guarantee; fine-tuning further recovers quality after pruning. \emph{Right:} The pruning fraction increases with tolerance and approaches the $90\%$ PUP 3D-GS operating point at $\epsilon\approx50\%$, exposing a trade-off in assured quality that fixed-rate pruning leaves implicit.
}
\label{fig:ex-pruning}
\end{figure*}

\subsection{Free-Space Assertion}
\label{subsec:exp-free-space}

We next consider whether calibrated depth uncertainty can support free-space assertions, a component relevant to tasks such as trajectory planning. Along the ray of a pixel $\vp$, the space before its true surface depth $z(\vp)$ is considered `free'. A rendered depth estimate $\hat{z}(\vp)$ can be used to assert this space, but overestimating depth
can cause the assertion to extend beyond the surface, creating a potential collision risk. This setting is illustrated in \autoref{fig:free-space-assertion}. 

To limit such safety violations, we employ a conformal lower bound $L(\vp)$ on depth. Since a violation occurs only when $L(\vp) > z(\vp)$, we discard the interval upper bound and adapt the normalized score and interval construction in \autoref{eq:s4-conformal-interval} to the one-sided setting as $L(\vp)=\max\{0,\hat{z}(\vp) - u_{\text{D}}(\vp) \cdot \mathcal{Q}_{1-\epsilon}\}$ (see \autoref{app:exp-details-free-space}). The uncertainty score $u_{\text{D}}(\vp)$ is a natural choice here, as it measures variation in the depths of contributing primitives. Violations then correspond to one-sided miscoverage, while asserted free space (in \%, as a fraction of true available free space) serves as a proxy for interval efficiency, with a tighter lower bound yielding more free space at target rate $\epsilon$. 

\autoref{fig:free-space-assertion} reports our results on scenes from T\&T and Replica \cite{straub2019replica} for which true surface depths are available\footnote{On T\&T, scenes with laser scans include \emph{meetingroom, truck, barn, caterpillar, ignatius}; on Replica, all eight scenes contain depth information.}. Using the rendered depth directly yields violation rates of $10.75\%$ and $14.57\%$, respectively, well above the strict target of $\epsilon=1\%$. Using the uncalibrated score as a margin remains too permissive on T\&T and is conservative on Replica. After conformal calibration, all scores yield empirical violation rates close to $1\%$, while our approach using $u_{\text{D}}(\vp)$ retains the most free space among compared methods.





\subsection{Pruning with Conformal Risk Control}
\label{subsec:exp-pruning-control}

Finally, we apply conformal risk control (CRC)
\cite{angelopoulos2022conformal, angelopoulos2026conformal} to \emph{post-hoc} pruning of a converged 3D-GS model. Following \citet{hanson2025pup}, we consider ranking primitives by their loss sensitivity $\tau_k$ and pruning those with $\tau_k \leq t$, deemed redundant with limited influence on the loss. Let $\ell_{\text{full}}$ and $\ell_{\text{pruned}}(t)$ denote a view's PSNR before and after pruning, respectively. We then use CRC to select a threshold $t$ that controls the relative PSNR drop $\ell_{\text{rel}}(t) = 1 - (\ell_{\text{pruned}}(t)/\ell_{\text{full}})$ on average over future views, \ie, $\mathbb{E}[\ell_{\text{rel}}(t)] \leq \epsilon$, where $\epsilon$ is the user-specified tolerance (\autoref{eq:s2-conformal-risk-control}). 

This offers a compelling \emph{quality-first} perspective to pruning: the user specifies a tolerated fidelity loss, and calibration determines the corresponding pruning threshold and fraction. In contrast, \citet{hanson2025pup} (PUP 3D-GS) operate from a fixed $90\%$ pruning rate, with the resulting quality determined empirically and lacking formal assurances. For comparison, we follow their one-step pruning schedule and also consider optional fine-tuning. 

\noindent \autoref{fig:ex-pruning} shows the resulting quality--efficiency trade-off across MipNeRF360, T\&T, and DB. Increasing the tolerated drop permits more pruning and faster rendering (\emph{left}), while the observed mean PSNR drop remains below the prescribed tolerance throughout (\emph{center}). Fine-tuning after calibration can further recover quality at additional computational cost. The $90\%$ PUP 3D-GS pruning rate is approached at $\epsilon \approx 50\%$ on the CRC frontier (\emph{right}), making the assured quality \emph{vs.} pruning trade-off explicit and controllable.

\begin{table}[t]
    \centering
    \caption{
    \textbf{Pruning with per-view degradation loss.} A degradation occurs when a held-out view loses more than $\delta=30\%$ of its unpruned PSNR, and the target degradation rate is $\epsilon=10\%$. Across 19 scenes only CRC empirically meets this rate in every scene, while two empirical alternatives fail to ensure quality control.
    }
    \label{tab:pruning_risk}
    \small
    \renewcommand{\arraystretch}{1.0}
    \setlength{\tabcolsep}{3pt}
    \resizebox{\linewidth}{!}{%
    \begin{tabular}{@{}llcc@{}}
    \toprule
    \textbf{Method} & \textbf{Pruning Threshold}
      & \shortstack{\textbf{Degradation}\\\textbf{Rate (\%)}}
      & \shortstack{\textbf{Pruned}\\\textbf{Frac. (\%)}} \\
    \midrule
    PUP 3D-GS & Empirical, global rate & 35.3 & $80.0 \pm 0.0$ \\
    PUP 3D-GS & Empirical, per-scene rate & 32.3 & $81.1 \pm 8.2$ \\
    \textbf{Conf. 3D-GS} & CRC on loss $\ell_{\text{rel-view}}$ & \textbf{2.6} & $68.4 \pm 10.1$ \\
    \bottomrule
    \end{tabular}%
    }
    \vspace{-4mm}
\end{table}

\paragraph{Controlling per-view degradation.} Controlling the \emph{mean} PSNR drop does not directly limit the probability of large drops on individual views. We therefore also consider a
second loss formulation that triggers whenever the relative PSNR drop exceeds a particular user-specified level $\delta \in (0, 1)$. Applying CRC to this indicator loss ${\ell_{\text{rel-view}} = \mathds{1}\{\ell_{\text{rel}}(t) > \delta\}}$ yields a scene-specific pruning threshold targeting the stricter requirement of \emph{``at most $\delta$ PSNR degradation for at most $\epsilon$ of views''}. Our results in \autoref{tab:pruning_risk} affirm that only CRC achieves an empirical degradation rate notably below the target $\epsilon = 10\%$ in each of the 19 evaluated scenes, at the cost of pruning fewer primitives.

\section{Conclusion}
\label{sec:conclusion}

Motivated by the fact that uncertainty estimation, like much modeling, is inherently source- and task-specific, we introduce a flexible conformal prediction framework for uncertainty-aware 3D reconstruction. While we demonstrate our unifying approach across several downstream uses, our experiments are limited to 3D-GS, although the perspective transfers naturally to 3D-NeRF. Sensitivity to design choices (\eg, hyperparameters) is likewise inherited from the underlying reconstruction. We stress that conformal guarantees must be interpreted carefully: improper use can violate assumptions or instill a false sense of reliability. Important future directions include extending guarantees across scenes or sample definitions \cite{barber2023conformal, laufer2022efficiently, toccaceli2019combination}, and further applications such as floater removal \cite{li2024variational}, dynamic scenes \cite{kim20244d}, or combining multiple uncertainty signals into a single score \cite{gao2026uncertainty}.

\vspace{2mm}
\subsection*{Acknowledgments}
We appreciate the constructive feedback from peer reviews. This project was generously supported by the Bosch Center for Artificial Intelligence.

\vspace{2mm}
\subsection*{LLM Usage Statement}

Generative AI tools were employed to assist with providing feedback on research methodology and experimental design, supporting qualitative and thematic analysis, and as implementation aids for creating or editing code, and editing manuscript text. They were not used to formulate mathematical claims and supply critical ingredients without human oversight. The authors reviewed and verified all AI-assisted material and retain responsibility for the paper’s claims, implementation, and conclusions.




{
    \small
    \bibliographystyle{ieeenat_fullname}
    \bibliography{main}
}

\appendix

\onecolumn

\begin{center}
    {\Large \textbf{Conformal Uncertainty Calibration for 3D Gaussian Splatting}} \\
    \vspace{1mm}
    {\Large \textbf{--- Supplementary Materials ---}}
\end{center}
\label{appendix}

{\small \tableofcontents}
\noindent\makebox[\linewidth]{\rule{\textwidth}{0.4pt}}








\section{Additional Experiment Details}
\label{app:exp-details}

We provide additional experiment details below, including on conformal calibration (\autoref{app:exp-details-conformal-uq}), computation of uncertainty scores (\autoref{app:exp-details-unc-scores}), experiment-specific implementation protocols, and computational cost of conformal prediction (\autoref{app:computational-cost}). We also outline \textbf{two additional experiments not discussed in the main paper}: unlabeled feedforward model ranking using conformal metrics (\autoref{app:exp-details-model-selection}) and uncertainty-based densification of sparse reconstruction regions (\autoref{app:exp-details-densify-sparse}).


\subsection{Details on Conformal Uncertainty Calibration}
\label{app:exp-details-conformal-uq}

\paragraph{Sample definition and exchangeability.} Several sample definitions are possible in our setting, leading to different granularities and interpretations of the resulting guarantee. For instance, one may operate on whole views, pixel patches, or individual pixels, with corresponding trade-offs in interpretability, calibration set size, and plausibility of exchangeability. View-level samples are more independent, but typically yield either low data resolution (\ie~small $\mathcal{D}_{\text{cal}}$) or require more views, while patch-based designs are less natural to interpret. We therefore adopt individual pixels aggregated across calibration views. This matches the pixel-wise rendering process in \autoref{eq:s2-color-blending}, yields high sample resolution, and gives an intuitive guarantee on color prediction. A drawback is that neighboring pixels can be strongly correlated, compromising on exchangeability. To mitigate this, we employ a strategy of random subsampling of calibration pixels from available calibration views, which helps reduce local dependence and ensures the conformal quantile $\mathcal{Q}_{1-\epsilon}$ generalizes to unseen test pixels (which are not subsampled). 

\paragraph{Limitations.} We propose conformal prediction as a unifying calibration framework that is applied \emph{post-hoc} to a learned 3D-GS reconstruction and accommodates different uncertainty scores, each shaped by its own source of error or downstream goal. As a result, the informativeness of the resulting uncertainty maps depends on design choices made during learning of both the reconstruction model and scores (\eg, hyperparameters), whereas coverage is guaranteed irrespective of the chosen score. We further note that the coverage guarantee is marginal, \ie, it holds on average over pixels rather than for each pixel individually, and assumes exchangeability between calibration and novel views, as motivated above. Some care is therefore warranted in settings that depart from these conditions, such as under distribution shifts. While we instantiate and evaluate the framework for 3D-GS, calibration itself relies only on rendered views and extends naturally to 3D-NeRF given suitably defined uncertainty scores. 

\paragraph{Empirical coverage and prediction interval width.} Let us denote as $\mathcal{V}_{\text{test}}$ the set of unseen test views of image size $\mathcal{H} \times \mathcal{W}$ (height by width) in pixels. Employing our pixel-level sample definition, empirical coverage and prediction interval width are computed as global averages across all pixels in test views, that is
\begin{equation*}
\begin{split}
    \text{Cov} &= \frac{1}{|\mathcal{V}_{\text{test}}| \cdot \mathcal{H} \cdot \mathcal{W}} \sum_{v \in \mathcal{V}_{\text{test}}} \sum_{\vp} \mathds{1}\{ \vc(\vp_{n+1}) \in \mathcal{I}(\vp_{n+1}) \}, \\
    \text{Width} &= \frac{1}{|\mathcal{V}_{\text{test}}| \cdot \mathcal{H} \cdot \mathcal{W}} \sum_{v \in \mathcal{V}_{\text{test}}} \sum_{\vp} |\mathcal{I}(\vp_{n+1})|.
\end{split}
\end{equation*}
We stress that empirical coverage is a random quantity parametrized by a coverage distribution, and can thus slightly deviate from target coverage $(1 - \epsilon)$ based on factors such as calibration set size $n = |\mathcal{D}_{\text{cal}}|$ or strength of exchangeability conditions \cite{shafer2008tutorial, angelopoulos2024theoretical}. Specifically, the spread in empirical coverage is approximately proportional to $n^{-1/2}$, and hence shrinks as the calibration set size increases. Since our pixel-level sample definition admits very high data resolution (pixels are sampled from several high-resolution calibration views), the spread is negligible and hence coverage results (\eg~in \autoref{fig:main-coverage-width}) are reported purely as means over resampling trials.

\paragraph{Prediction interval baselines.} We illustrate the benefits of an adaptive conformal approach by comparing to related prediction interval constructions in \autoref{subsec:exp-unc-maps}. The adaptive interval (\autoref{eq:s4-conformal-interval}) is given as 
\begin{equation*}
    \mathcal{I}(\vp_{n+1}) = [\hat{\vc}(\vp_{n+1}) - u(\vp_{n+1}) \cdot \mathcal{Q}_{1-\epsilon}, \;\; \hat{\vc}(\vp_{n+1}) + u(\vp_{n+1}) \cdot \mathcal{Q}_{1-\epsilon}],
\end{equation*}
and we see that each baseline corresponds to a slight modification:

\begin{itemize}[leftmargin=13pt]
    \item \textbf{Fixed-width}: We employ conformal prediction to compute a quantile $\mathcal{Q}_{1-\epsilon}$, but instead of adaptive, normalized scores we employ absolute residual scores of the form $s(\vc(\vp), \hat{\vc}(\vp)) = r(\vp)$. Hence we can interpret the interval construction as consistently setting $u(\vp) = 1.0$, resulting in a fixed width of $2 \cdot \mathcal{Q}_{1-\epsilon}$.

    \item \textbf{Median}: We consider a non-parametric, but purely empirically-driven scaling factor for $u(\vp)$. Under account of robustness to heavier tails, we take $\mathcal{Q}_{\text{median}} = \texttt{median}(\mathcal{S}_{\text{cal}})$ to be the median of calibration scores, matching the typical normalized residual magnitude. This helps illustrate the tail-calibration benefit of conformal prediction, as opposed to an empirical center-of-mass fit.

    \item \textbf{Gaussian}: We also consider a parametric quantile under Gaussianity assumptions. To that end, we estimate Gaussian location parameters on the score set $\mathcal{S}_{\text{cal}}$, given by the empirical mean $\hat{\mu}_{\mathcal{S}} = \texttt{mean}(\mathcal{S}_{\text{cal}})$ and variance $\hat{\sigma}^2_{\mathcal{S}} = \texttt{var}(\mathcal{S}_{\text{cal}})$. The relevant Gaussian quantile is then the offset $\mathcal{Q}_{\text{normal}} = \hat{\mu}_{\mathcal{S}} \,+\, \mathbf{\Phi}^{-1}(1 - \epsilon) \cdot \hat{\sigma}^2_{\mathcal{S}}$, where $\mathbf{\Phi}^{-1}(1 - \epsilon)$ denotes the standard normal quantile at $(1 - \epsilon)$. This parametric baseline takes the correct quantile under an approximately Gaussian condition, but principally does not offer finite-sample guarantees on coverage.
\end{itemize}

\noindent We note that both Median and Gaussian prediction interval baselines leverage the same underlying information set $\mathcal{S}_{\text{cal}}$ as the adaptive conformal approach, and hence differ only in how the information is leveraged for interval construction.


\subsection{Computation of Uncertainty Scores}
\label{app:exp-details-unc-scores}

We detail the four renderer-derived uncertainty scores used as adaptive scaling terms in conformal scoring. For each learned 3D-GS representation, we render RGB images together with per-pixel scalar uncertainty maps on calibration and test views. 2D-intrinsic scores are computed directly from rendering statistics at each pixel, while 3D-intrinsic scores are first estimated per primitive and then rendered into image space using the render process in \autoref{eq:s2-color-blending}. The equations below define the raw, underlying scores. Before conformal scoring, each score is min-max normalized to $u(\vp) \in (0,1]$.

\paragraph{Color variance $u_{\text{C}}(\vp)$.}
Per-pixel color variance measures the variability of the RGB values of Gaussians contributing to a pixel, weighted by their contributions $w_k$. Since 3D-GS represents color via spherical harmonics, we first evaluate each Gaussian's spherical harmonics coefficients to obtain view-dependent RGB values $\vc_k$. For a pixel $\vp$, we denote the total accumulated rendering weight as
\begin{equation*}
W(\vp) = \sum_{k \in \mathcal{K}(\vp)} w_k(\vp).
\end{equation*}
Using the accumulated weight $W(\vp)$, we compute the weighted first and second moments of the contributing view-dependent RGB values as
\begin{equation*}
\bar{\vc}(\vp) = \frac{1}{W(\vp)} \sum_{k \in \mathcal{K}(\vp)} w_k(\vp) \cdot \vc_k, \qquad \tilde{\vc}^{2}(\vp) = \frac{1}{W(\vp)} \sum_{k \in \mathcal{K}(\vp)} w_k(\vp) \cdot \vc_k^{2},
\end{equation*}
where $\vc_k^{2}$ denotes the elementwise (Hadamard) square over RGB channels. We obtain the per-channel variance and average it over RGB to form the final scalar uncertainty score, that is
\begin{equation*}
\text{Var}_{\text{col}}(\vp) = \tilde{\vc}^{2}(\vp) - \bar{\vc}(\vp)^{2}, \quad \text{and finally } \quad u_{\text{C}}(\vp) = \frac{1}{3} \sum_{d \in \{\text{R},\text{G},\text{B}\}} \text{Var}_{\text{col}, d}(\vp).
\label{eq:color-variance}
\end{equation*}
The resulting map $u_{\text{C}}(\vp)$ is a view-dependent 2D uncertainty score. High values indicate that a pixel is formed by blending Gaussians with inconsistent colors, which often occurs near boundaries, thin structures, occlusions, floaters, and view-dependent appearance changes. 

\paragraph{Depth variance $u_{\text{D}}(\vp)$.} Depth variance captures geometric instability in the rendered view. For each Gaussian, we compute its camera-space depth $z_k$ from the transformed 3D center and use it as the rendered geometric quantity. Using the same compositing weights $w_k(\vp)$ and normalization $W(\vp)$ as above for color variance, we compute the weighted mean and second moment of depth as
\begin{equation*}
\bar{z}(\vp) = \frac{1}{W(\vp)} \sum_{k \in \mathcal{K}(\vp)} w_k(\vp) \cdot z_k, \qquad \tilde{z}^{2}(\vp) = \frac{1}{W(\vp)} \sum_{k \in \mathcal{K}(\vp)} w_k(\vp) \cdot z_k^{2}.
\end{equation*}
The depth uncertainty score is then the corresponding weighted variance, that is
\begin{equation*}
u_{\text{D}}(\vp) = \tilde{z}^{2}(\vp) - \bar{z}(\vp)^{2}.
\end{equation*}
This score is high when a pixel receives contributions from Gaussians at inconsistent depths, indicating geometric ambiguity along the ray, such as floaters in front of a surface or blending across depth discontinuities. A viable alternative is to instead compute the inverse depth variance $u_{\text{D}^{-1}}(\vp)$, obtained by replacing $z_k$ with $z_k^{-1}$ in both moments. This variant weights near-camera primitives more strongly, making the score sensitive to floaters and foreground artifacts that often dominate rendering errors~\cite{hu2024cg}, as highlighted in \autoref{fig:app-unc-map-1}.

\paragraph{Primitive visibility $u_{\text{V}}(\vp)$.} Primitive visibility measures how strongly each Gaussian primitive is supported by the training views. For each primitive $k$, we accumulate its contributions over training pixels where it appears among the first $K$ contributors along the ray in front-to-back compositing order:
\begin{equation*}
\nu_k = \sum_{v \in \mathcal{V}_{\text{train}}} \sum_{\vp} \mathds{1}\left\{k \in \mathcal{K}_{K}(\vp)\right\} \cdot w_k(\vp),
\label{eq:visibility}
\end{equation*}
where $\mathcal{K}_{K}(\vp) \subseteq \mathcal{K}(\vp)$ denotes the first $K$ contributing primitives at pixel $\vp$ from the total contributing primitive set. Since the accumulated visibility scores are heavy-tailed, we log-compress and normalize $\nu_k$ to $[0,1)$ before computing uncertainty, and continue to denote the normalized score by $\nu_k$ for brevity. The per-primitive uncertainty is then given by the complement $(1 - \nu_k) \in (0,1]$, hence weakly observed primitives receive high uncertainty. Finally, we render this per-primitive uncertainty into image space using the standard render process in \autoref{eq:s2-color-blending}, \ie, $u_{\text{V}}(\vp) = \texttt{render}(1 - \nu_k)$. This score highlights primitives weakly anchored by direct evidence, including floaters, back-facing geometry, and regions inferred from sparse or oblique observations.

\paragraph{Primitive sensitivity $u_{\text{S}}(\vp)$.} Primitive sensitivity measures how strongly each Gaussian affects reconstruction quality through the training objective. Following PUP-3D-GS \cite{hanson2025pup}, we define sensitivity with respect to a primitive's spatial parameters $(\vmu_k, \vs_k)$ via the local curvature of the training loss, \ie, $\tau_k = \log \left| \nabla_k^2 \mathcal{L}_{\text{train}} \right|$. In practice, we approximate this curvature by accumulating a per-primitive Fisher block $\mF_k \in \mathbb{R}^{6 \times 6}$ (since $\vmu_k \in \mathbb{R}^3$ and $\vs_k \in \mathbb{R}^3$) over training views as a tractable surrogate for the Hessian, and compute the log-volume score
\begin{equation*}
\tau_k = \sum_i \log \left( \max \left( \sigma_i(\mF_k), \varepsilon \right) \right),
\label{eq:pup-sensitivity}
\end{equation*}
where $\sigma_i(\mF_k)$ denotes the singular values of $\mF_k$ and $\varepsilon$ ensures numerical stability. Large $\tau_k$ indicates primitives whose perturbation strongly affects the training loss and rendered reconstruction, while low $\tau_k$ corresponds to weakly influential primitives. We obtain the pixel-wise sensitivity map by rendering the per-primitive scores through the standard render process in \autoref{eq:s2-color-blending}, \ie, $u_{\text{S}}(\vp) = \texttt{render}(\tau_k)$.






\subsection{Active View Selection}
\label{app:exp-details-active-view}

\paragraph{Acquisition protocol.} For this task, we study the effectiveness of calibrated uncertainty for next-best-view selection. We follow the POp-GS \cite{wilson2025pop} protocol, adopting its sequential active view selection setup with a finite view budget on MipNeRF360. After reserving a hold-out calibration set $\mathcal{V}_{\text{cal}}$ we split the remaining views following the standard LLFF protocol~\cite{mildenhall2019local}. This means every 8-th view is assigned to the test set, and the remainder are used for training and candidate selection. Each 3D-GS model is initialized with four initial training views selected by deterministic farthest-point sampling (FPS)~\cite{wilson2025pop, jiang2024fisherrf}, which ensures identical initial views and random seeds across methods. Additional views are then selected iteratively using an acquisition rule until a total of 20 views is acquired. With $v$ training views, the model is optimized for $100 \cdot v$ iterations before the next acquisition (\eg, $100 \cdot 4 = 400$ iterations for the initial views at $v = 4$), and for $2\,600$ iterations after the final acquisition, resulting in a cumulative total of $21\,000$ iterations.


\paragraph{Acquisition signal.} We employ primitive visibility $u_{\text{V}}(\vp)$ as our uncertainty score, a natural choice here as it measures how well each primitive is supported by obtained training views, precisely what the acquisition targets. First, per-Gaussian uncertainty is computed from the current training views and rendered to the calibration views $\mathcal{V}_{\text{cal}}$ as a per-pixel map, and subsequently conformally calibrated, yielding $\mathcal{Q}_{1-\epsilon}$. For acquisition scoring, each candidate view $v_{\text{cand}} \in \mathcal{V}_{\text{cand}}$ is scored by how much its acquisition into the training set is estimated to reduce conformal interval width across all training and candidate views. Given the candidate's rendered uncertainty score $u_{\text{V}}(\vp)$, we denote by $|\mathcal{I}(\vp)|=2\cdot u_{\text{V}}(\vp)\cdot \mathcal{Q}_{1-\epsilon}$ the interval width at pixel $\vp$ \emph{without} the visibility gains of acquiring $v_{\text{cand}}$, and $|\mathcal{I}^{+}(\vp)|$ the width \emph{with} acquiring the view, yielding a view-level score 
\begin{equation*}
s(v_{\text{cand}})\propto\sum_{v\in\mathcal{V}_{\text{train}}\cup\mathcal{V}_{\text{cand}}}\;\sum_{\vp}\,\big[\,|\mathcal{I}(\vp)|-|\mathcal{I}^{+}(\vp)|\,\big],
\end{equation*}
with a positive value denoting meaningful interval reduction by effective visibility gains. Since a primitive contributes to pixels in several views, a candidate that covers sparsely supported primitives reduces widths across all of these views, whereas a candidate close to the current training views mostly re-observes well-supported primitives and offers little further reduction. Thus, the acquisition criterion naturally discourages repeatedly sampling nearby views and promotes view diversity. The highest-scoring view is added to the training set, and the model is optimized following the standard protocol mentioned above.

\paragraph{Baselines.} We compare against six baselines: FisherRF \cite{jiang2024fisherrf}, a Fisher information based selector; POp-GS \cite{wilson2025pop}, an optimal experimental design method; Manifold \cite{lyu2024manifold}, a stochastic manifold modeling approach; PRIMU \cite{gottwald2025primu}, a pixel-wise uncertainty regressor; 3DGS-U \cite{galappaththige2026predictive}, a least-squares predictive uncertainty method; and finally a simple Uniform Sampling baseline. We report the results by \citet{wilson2025pop} for POp-GS and run all other baselines ourselves. Since Manifold's pipeline follows a custom protocol, we use its official code for view selection and train on our pipeline, as is done in prior work \cite{gottwald2025primu, galappaththige2026predictive}.


\subsection{Free-Space Assertion}
\label{app:exp-details-free-space}

\paragraph{Depth data.} Free-space assertion (\autoref{subsec:exp-free-space}) requires true surface depth, so we evaluate it on a separate set of scenes. For T\&T, we include \emph{meetingroom} and \emph{truck} from our main setup, and add \emph{barn}, \emph{caterpillar} and \emph{ignatius}, which also come with public laser scans. The added scenes follow the same data split and reconstruction pipeline as our main experiments. We obtain true depths $z(\vp)$ by aligning each laser scan to our reconstruction and rendering its depth into every calibration and test view, and evaluate only on pixels covered by the scan. For Replica~\cite{straub2019replica}, we use eight indoor scenes (\emph{room0--2}, \emph{office0--4}) together with the depth maps and camera poses provided by the dataset for every pixel.

\paragraph{One-sided conformal score.} For the one-sided setting, we use the normalized score from \autoref{eq:s4-conformal-score-max} but employ a \emph{signed} residual rather than absolute residual, \ie, the score $s(\vp)=(\hat{z}(\vp)-z(\vp))/u(\vp)$. Hence only depth \emph{over}-estimation yields a conformal calibration signal, in line with our safety definition for this experiment. The uncertainty score $u(\vp)$ equates depth variance $u_{\text{D}}(\vp)$ for our implementation, and the respective uncertainty score for each considered baseline. The conformal quantile $\mathcal{Q}_{1-\epsilon}$ is computed per scene over all calibration pixels and clipped to zero if negative (which can occur for a signed score), such that free space beyond $\hat{z}(\vp)$ is never asserted. Violation rates and asserted free space are averaged globally across all five T\&T and eight Replica scenes.

\paragraph{Baselines.} We compare our conformal lower bound decision rule with two uncalibrated variants and other existing uncertainty methods. Considered uncalibrated decision rules either assert free space up to the rendered depth $\hat{z}(\vp)$ directly, or use $u_{\text{D}}(\vp)$ as a margin \emph{without} conformal calibration, \ie, where $\mathcal{Q}_{1-\epsilon} = 1.0$ is fixed. Baselined existing methods are calibrated by us with the same conformal procedure as our lower bound rule, so that differences in asserted free space reflect the quality and informativeness of the uncertainty score and are directly comparable. Of these, FisherRF, WarpRF, PRIMU and PRIMU* are computed on the same 3D-GS reconstruction and make use of the same rendered depth. The baseline var3DGS learns a distribution over Gaussians during training and cannot be applied to a fixed reconstruction. We therefore retrain it per scene with its native training schedule, sample 10 models from the learned distribution, and use the mean and standard deviation of their rendered depths as $\hat{z}(\vp)$ and $u(\vp)$, respectively.

\subsection{Pruning with Conformal Risk Control}
\label{app:exp-details-pruning-control}

Following PUP 3D-GS~\cite{hanson2025pup}, we rank primitives by their loss sensitivity $\tau_k$. Pruning of primitives is considered for a finite grid of thresholds $t \in [0, 1]$, and primitives for which $\tau_k \leq t$ holds true are removed. $\ell_{\text{rel}}(t)$ is then evaluated as a particular threshold's incurred PSNR drop on a given calibration view, and CRC outlines the condition in \autoref{eq:s2-conformal-risk-control} over all calibration views to pick the final calibrated threshold. We note that CRC requires a loss that is monotone in the threshold decision, \ie, $\ell_{\text{rel}}(t)$ should monotonely increase as $t$ increases, since primitive information is removed. However, small pruning ratios can effectively remove redundant primitives and promote PSNR improvements (\ie, a decrease in $\ell_{\text{rel}}(t)$), hence in practice we additionally enforce monotonicity over increasing thresholds $t$ by taking a running maximum of the loss at every view.

For the finetuned results in \autoref{fig:ex-pruning}, we follow the one-step schedule of PUP 3D-GS and finetune for $10\,000$ iterations after the threshold is selected. For controlling per-view degradation (\autoref{tab:pruning_risk}), we apply the same procedure to $\ell_{\text{rel-view}}$ with $\delta = 30\%$ and $\epsilon = 10\%$. The two empirical comparisons in \autoref{tab:pruning_risk} differ in how many thresholds they select: the first selects a \emph{single pruning fraction shared by all scenes}, equating the largest rate whose mean relative PSNR drop on the calibration views, averaged over all scenes, is at most $\delta$, whereas the second selects a \emph{separate pruning fraction for each scene}, namely the largest one whose mean relative PSNR drop over that particular scene's calibration views is at most $\delta$.

\subsection{Unlabeled Feedforward Model Ranking}
\label{app:exp-details-model-selection}

\paragraph{Motivation.} Beyond scene-specific reconstruction, we also ask whether conformal information can help rank feedforward 3D-GS models when ground-truth labels are unavailable. Image quality metrics such as PSNR provide a straightforward way to compare models when ground-truth (labelled) views are available: we evaluate and select the model with the highest-scoring PSNR on these views. When transferring to new, unlabeled scenes, this supervised quality metric cannot be measured directly, and the ranking on an initial training domain may no longer reflect which model performs best. We posit that unsupervised and easily computable conformal information such as conformal interval widths can instead act as a meaningful \emph{proxy} to guide model ranking and choice. 

\paragraph{Ranking models and protocol.} To test our hypothesis, we consider ranking four models with public checkpoints trained on RealEstate10K (RE10K)~\cite{zhou2018stereo}: the pose-conditioned models DepthSplat~\cite{Xu_2025_CVPR}, IDESplat~\cite{long2026idesplat}, and TranSplat~\cite{zhang2025transplat}, as well as the pose-free model SelfSplat~\cite{kang2025selfsplat}. For a within-dataset transfer of model rankings, we evaluate on all 38 scenes from the RE10K test split, where each model receives the same two context views following the pixelSplat~\cite{charatan2024pixelsplat} evaluation protocol. Likewise, for across-dataset transfer of model rankings we evaluate on 40 DTU scenes~\cite{jensen2014large} without fine-tuning, also with two context views per scan. We filter out pixels from unreconstructed regions for a fair performance comparison. Likewise, all predicted Gaussian primitives are rendered at the non-context views using the same 3D-GS rasterizer, ensuring that we compare the predicted representation rather than renderer-specific artifacts. 

To permit both within-dataset and across-dataset transfer we only calibrate on RE10K, where non-context views are split into calibration and test partitions. Since a single feedforward model is shared across scenes, we calibrate its color variance score $u_{\text{C}}(\vp)$ per model rather than per scene, pooling over all calibration pixels and at a target coverage rate of 90\%. Ranking results on the RE10K test split for all scenes are computed via cross-validation, while DTU directly evaluates the transfer of calibrated conformal information from RE10K onto a new dataset. For each dataset, supervised model ranking (requiring ground-truth labeled test views) is measured by each model's mean PSNR, while unsupervised conformal model ranking (requiring only a labeled calibration set, but not labeled test views) is measured by its mean conformal interval width. In all cases we average over test views and dataset scenes. As a pose-free model, SelfSplat uses one extra frame per scene with its camera pose, and is aligned to each dataset's coordinates using the two context frames. \autoref{tab:uncertainty_lf} reports the resulting model ranking results, affirming conformal width can act as a viable unsupervised proxy for supervised quality metrics.

\subsection{Densification of Sparse Reconstructions}
\label{app:exp-details-densify-sparse}

\paragraph{Densification protocol.} For sparse-region densification, we evaluate whether conformal uncertainty can identify primitives that require refinement under limited training views on the DB dataset \cite{DeepBlending2018}. Since densification is already a core part of standard 3D-GS optimization~\cite{kerbl20233d} (\emph{split-and-clone}), we do not replace the default gradient-based criterion but interleave it with conformal uncertainty-based primitive ranking. We use 10 training views and 5 calibration views sampled from the predefined splits via farthest-point sampling (FPS). Starting from standard 3D-GS optimization, densification is performed every 100 iterations from iteration 500 to 15{,}000, and training continues to 30{,}000 iterations. Concretely, every 500 iterations, we replace the gradient-based selection step with conformal selection, while intermediate densification events continue to use the standard 3D-GS gradient criterion.

\paragraph{Densification signal.} At every conformal replacement step, we compute each primitive's sensitivity score from the current reconstruction and render it on the calibration views as a per-pixel map $u_{\text{S}}(\vp)$. Primitive sensitivity is a natural score for densification, as it identifies primitives whose perturbation most affects the training objective and therefore where additional capacity is likely to improve reconstruction. Using residuals $r(\vp)$ on $\mathcal{V}_{\text{cal}}$, we calibrate $u_{\text{S}}(\vp)$ and obtain the conformal quantile $\mathcal{Q}_{1-\epsilon}$. We then define the conformal excess
$
e(\vp)=\bigl[r(\vp) - u_{\text{S}}(\vp) \cdot \mathcal{Q}_{1-\epsilon} \bigr]_{+},
$
which is nonzero only at calibration pixels where the calibrated interval fails to cover the residual. This pixel-level excess is assigned back to primitives through the first $K$ (here, $K=40$) contributors along the ray in front-to-back compositing order. This way, primitives are ranked by their $\alpha_k$-weighted involvement in under-covering across calibration pixels.

To preserve the standard 3D-GS densification budget, we first simulate a densification pass to obtain the number of \emph{clone} and \emph{split} operations that the gradient-based criterion would have selected. We keep the same small/large scale partition used by standard 3D-GS, but rank primitives within each class by the conformal score instead of the gradient criterion. The top-ranked small Gaussians are cloned, the top-ranked large Gaussians are split, and the standard pruning step is applied before training resumes. \autoref{fig:ex-densification} shows the densification trajectory, and \autoref{tab:db_main} presents the quantitative results.


\subsection{Computational Cost of Rendering and Calibration}
\label{app:computational-cost}

\begin{table}[h]
\centering
\caption{
\textbf{The computational cost of rendering and calibration.} We apply our framework to a trained 3D-GS model on an NVIDIA RTX A6000 GPU, averaged over all 19 scenes (\autoref{sec:exp}). Computational costs for uncertainty scoring and rendering are reported as multiples relative to a standard render step using the same rasterizer build; $u_{\text{D}}$ and $u_{\text{D}^{-1}}$ are rendered together. Calibration runs are executed on the CPU.
}
\label{tab:supp_cost}
\setlength{\tabcolsep}{5pt}
\resizebox{0.45\linewidth}{!}{%
\begin{tabular}{lc}
\toprule
\textbf{Pipeline Step} & \textbf{Computational Runtime} \\
\midrule
Base render & $8.9$\,ms per view \\
Rendering $u_{\text{V}}$, $u_{\text{S}}$ & $0.98\,\times$ base \\
Rendering $u_{\text{C}}$ & $3.05\,\times$ base \\
Rendering $u_{\text{D}}$, $u_{\text{D}^{-1}}$ & $4.92\,\times$ base \\
One-time $\nu_k$ / $\tau_k$ aggregation & 63\,s / 71\,s \\
Conformal calibration (CPU) & 0.2 -- 0.3\,s \\
\bottomrule
\end{tabular}
}
\end{table}

\noindent The efficiency of split conformal prediction is well known in the literature~\cite{angelopoulos2024theoretical}. To quantify it in our setting, we measure the cost of our conformal framework on an NVIDIA RTX A6000 GPU across scenes, reported in \autoref{tab:supp_cost}. Scoring and rendering an uncertainty map costs in the range of $0.98$ -- $4.92\,\times$ the runtime of a standard render, depending on the score. Visibility and sensitivity additionally require a one-time per-scene aggregation over training views. Calibration itself only computes simple nonconformity score and empirical quantile operations over calibration pixels, and is efficient with under $0.3$\,s across scenes on the CPU, and no need for GPU computation or memory. In general, our experiments are executed on a single GPU and complete in under a day.



\section{Additional Experiment Results}
\label{app:exp-results}


\begin{figure}[ht]
    \centering
    \includegraphics[width=0.98\textwidth]{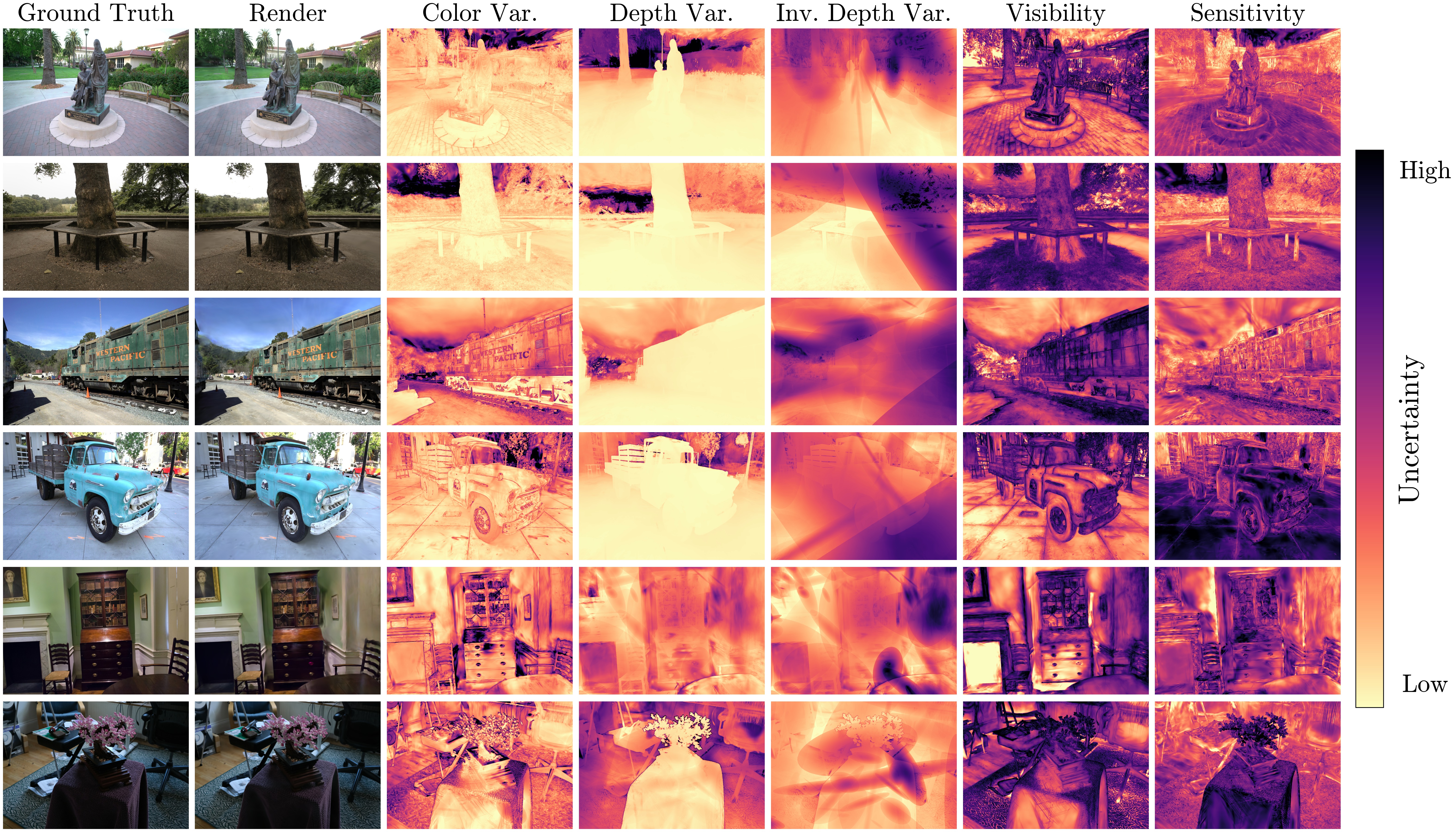}
    \caption{
    \textbf{Additional qualitative examples of uncertainty maps.} \emph{From left to right:} For each scene we show the ground-truth view, the corresponding 3D-GS rendering, and calibrated uncertainty maps obtained from different pixel-wise scores $u(\vp)$ plugged into our conformal framework. We include inverse depth variance alongside regular depth variance, which further amplifies foreground artifacts such as floaters.
    }
    \label{fig:app-unc-map-1}
\end{figure}

\paragraph{Uncertainty Scores and Maps.} \autoref{fig:app-unc-map-1} and \autoref{tab:uncertainty_proxy_ause_pearson} provide complementary qualitative and quantitative analyses of considered calibrated uncertainty scores. \autoref{fig:app-unc-map-1} complements \autoref{fig:main-uncertainty-maps} with additional scene visualizations, while \autoref{tab:uncertainty_proxy_ause_pearson} provides a comparison of scores on the basis of metrics directly tied to reconstruction error (AUSE and $\rho$). The comparison of calibrated scores in terms of conformal coverage and width is given in \autoref{fig:main-coverage-width}. 

Qualitatively, scores differ in their exposed reconstruction ambiguities. Color variance highlights appearance inconsistency, boundary blending, and view-dependent effects. Depth variance captures geometric ambiguity along the viewing ray and is largest in distant, weakly constrained regions such as the far background and sky. Inverse depth variance instead weights near-camera primitives more strongly and therefore accentuates floaters and foreground inconsistencies. Primitive visibility identifies weakly observed regions, and sensitivity emphasizes visually influential structures and fine details.

Quantitatively, color variance $u_{\text{C}}(\vp)$ achieves the strongest alignment with RGB reconstruction errors across datasets, which is intuitive given its direct connection to rendered image appearance. Hence, we compare our approach leveraging this score, \ie, Conformal 3D-GS with color variance $u_{\text{C}}(\vp)$, to baseline methods in \autoref{fig:main-unc-semantic-comp}. Depth variance, inverse depth variance and sensitivity are less correlated with RGB-based residuals, which is also interpretable since geometric artifacts may not always translate directly into large image-space errors. Visibility $u_{\text{V}}(\vp)$ is then the more competitive 3D-intrinsic score.

\begin{table}[ht]
\centering
\caption{
\textbf{Uncertainty score comparison.}
Calibrated uncertainty scores are compared separately across datasets MipNeRF360, DB, T\&T, and the overall union of scenes, evaluated by area under the sparsification error (AUSE) and Pearson correlation $\rho$. We also include inverse depth variance alongside regular depth variance. Color variance consistently achieves the strongest alignment with reconstruction error.
}
\label{tab:uncertainty_proxy_ause_pearson}
\setlength{\tabcolsep}{6pt}
\resizebox{\linewidth}{!}{%
\begin{tabular}{lcccccccc}
\toprule
\textbf{Uncertainty Score}
& \multicolumn{2}{c}{\textbf{MipNeRF360}}
& \multicolumn{2}{c}{\textbf{DB}}
& \multicolumn{2}{c}{\textbf{T\&T}}
& \multicolumn{2}{c}{\textbf{Overall}} \\
\cmidrule(lr){2-3}
\cmidrule(lr){4-5}
\cmidrule(lr){6-7}
\cmidrule(lr){8-9}
& \textbf{AUSE ($\downarrow$)}
& \textbf{$\rho$ ($\uparrow$)}
& \textbf{AUSE ($\downarrow$)}
& \textbf{$\rho$ ($\uparrow$)}
& \textbf{AUSE ($\downarrow$)}
& \textbf{$\rho$ ($\uparrow$)}
& \textbf{AUSE ($\downarrow$)}
& \textbf{$\rho$ ($\uparrow$)} \\
\midrule
Color Variance $u_{\text{C}}(\vp)$
& \textbf{0.320} & \textbf{0.320}
& \textbf{0.289} & \textbf{0.413}
& \textbf{0.341} & \textbf{0.200}
& \textbf{0.318} & \textbf{0.312} \\
Depth Variance $u_{\text{D}}(\vp)$
& 0.572 & 0.052
& 0.648 & -0.020
& 0.477 & 0.156
& 0.567 & 0.060 \\
Inverse Depth Variance $u_{\text{D}^{-1}}(\vp)$
& 0.590 & 0.035
& 0.563 & 0.042
& 0.524 & 0.108
& 0.566 & 0.056 \\
Visibility $u_{\text{V}}(\vp)$
& 0.500 & 0.130
& 0.374 & 0.240
& 0.478 & 0.169
& 0.461 & 0.169 \\
Sensitivity $u_{\text{S}}(\vp)$
& 0.613 & 0.018
& 0.504 & 0.087
& 0.720 & -0.108
& 0.613 & 0.003 \\
\bottomrule
\end{tabular}
}
\end{table}


\paragraph{Active View Selection.} While our conformal framework is principally agnostic to the choice of score, view acquisition by estimated interval width reduction requires anticipating how global uncertainty changes once a candidate view is incorporated. For our set of considered uncertainty scores, this is made possible for the two 3D-intrinsic scores $u_{\text{V}}(\vp)$ and $u_{\text{S}}(\vp)$, as they are computed \emph{per primitive} and over training views. \autoref{tab:activeview_scores} complements \autoref{fig:activeview_table} by evaluating our AVS strategy with sensitivity as a score underlying the acquisition signal, showing comparable performance to our primary choice of primitive visibility.

\begin{table}[ht]
\centering
\caption{
\textbf{Active view selection comparison for two 3D-intrinsic uncertainty scores.} On MipNeRF360, switching the uncertainty score underlying our acquisition signal from primitive visibility $u_{\text{V}}(\vp)$ to primitive sensitivity $u_{\text{S}}(\vp)$ yields similar performance.
}
\label{tab:activeview_scores}
\renewcommand{\arraystretch}{1.0}
\setlength{\tabcolsep}{4pt}
\begin{tabular}{lccc}
\toprule
\textbf{Uncertainty Score} & \textbf{PSNR ($\uparrow$)} & \textbf{SSIM ($\uparrow$)} & \textbf{LPIPS ($\downarrow$)} \\
\midrule
Visibility $u_{\text{V}}(\vp)$ & 21.78 & 0.642 & 0.391 \\
Sensitivity $u_{\text{S}}(\vp)$ & 21.74 & 0.639 & 0.391 \\
\bottomrule
\end{tabular}
\end{table}


\paragraph{Free-Space Assertion.} Our quantitative results on free-space assertion in \autoref{fig:free-space-assertion} evaluate for a relatively strict $\epsilon = 1 \%$ target rate on permissible violations or collision risks. To supplement the result, we also report results for an extremely stringent target rate of $\epsilon=0.1\%$ in \autoref{tab:supp-free-space-01}, leaving the experiment setup otherwise unchanged to \autoref{subsec:exp-free-space}. 

Our observations are consistent in that uncalibrated rules are unaffected by a change in calibration target $\epsilon$, while after conformal calibration all baselined scores yield violation rates close to target. The stricter violation requirement reduces asserted free space across all approaches relative to $\epsilon=1\%$, but our approach using $u_{\text{D}}(\vp)$ continues to retain the most free space on both datasets.

\begin{table}[ht]
\centering
\small
\renewcommand{\arraystretch}{1.0}
\setlength{\tabcolsep}{4pt}
\begin{tabular}{lcccc}
\toprule
\textbf{Method}
& \multicolumn{2}{c}{\textbf{T\&T}}
& \multicolumn{2}{c}{\textbf{Replica}} \\
\cmidrule(lr){2-3}
\cmidrule(lr){4-5}
& \textbf{Violation} & \textbf{Free Space}
& \textbf{Violation} & \textbf{Free Space} \\
& \textbf{Rate (\%)} & \textbf{(\%, $\uparrow$)}
& \textbf{Rate (\%)} & \textbf{(\%, $\uparrow$)} \\
\midrule
Rendered depth $\hat{z}(\vp)$ & 10.75 & 89.4 & 14.56 & 97.5 \\
Uncalibrated $u_{\text{D}}(\vp)$ & 4.88 & 85.4 & 0.013 & 84.8 \\
\midrule
FisherRF \cite{jiang2024fisherrf} & 0.090 & 2.0 & 0.085 & 61.7 \\
WarpRF \cite{safadoust2026warprf} & 0.099 & 16.9 & 0.103 & 77.8 \\
PRIMU \cite{gottwald2025primu} & 0.097 & 10.5 & 0.091 & 71.8 \\
PRIMU* \cite{gottwald2025primu} & 0.105 & 8.0 & 0.091 & 67.7 \\
var3DGS$^\dagger$ \cite{li2024variational} & 0.085 & 27.5 & 0.100 & 72.1 \\
\textbf{Conformal 3D-GS} & 0.086 & \textbf{30.0} & 0.102 & \textbf{90.8} \\
\bottomrule
\end{tabular}
\caption{
\textbf{Calibrated free-space assertion at a stricter target.} Empirical violation rates and fractions of true free space retained on T\&T and Replica~\cite{straub2019replica} for $\epsilon=0.1\%$, an extremely strict target rate. After conformal calibration, all baselined scores yield violation rates close to target, while $u_{\text{D}}$ retains most free space on both datasets among these. $^\dagger$var3DGS uses depth from its own retrained model. 
}
\label{tab:supp-free-space-01}
\end{table}

\begin{figure}[h]
  \centering
  \begin{subfigure}{\textwidth}
    \centering
    \includegraphics[width=0.7\textwidth]{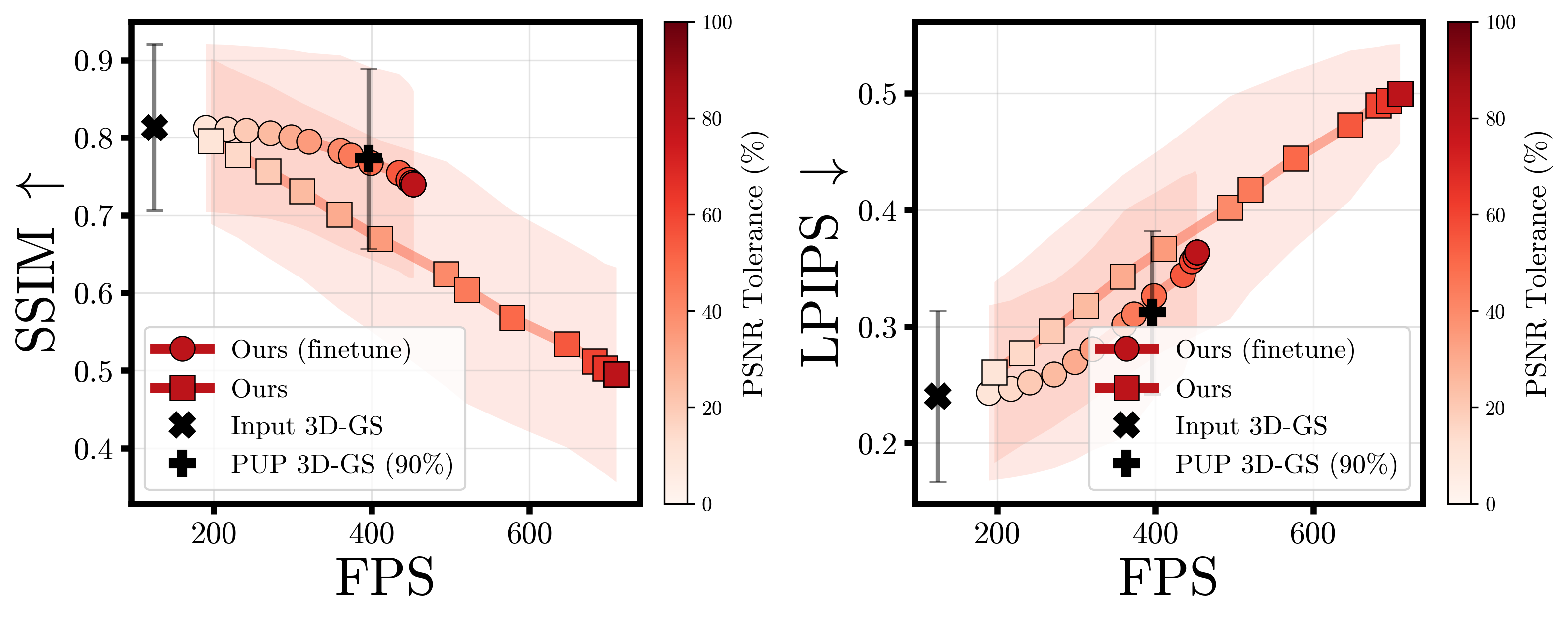}
    \caption{
    Similar to the PSNR \emph{vs.} FPS trade-off observed in \autoref{fig:ex-pruning}, higher PSNR loss tolerances permit more efficient rendering (FPS) at a cost in SSIM (the metric decreases) respective LPIPS (the metric increases), with each metric's cost reflected by the slope of change.
    }
    \label{fig:app-risk-control-ssim-lpips}
  \end{subfigure}

  \begin{subfigure}{\textwidth}
    \centering
    \includegraphics[width=\textwidth]{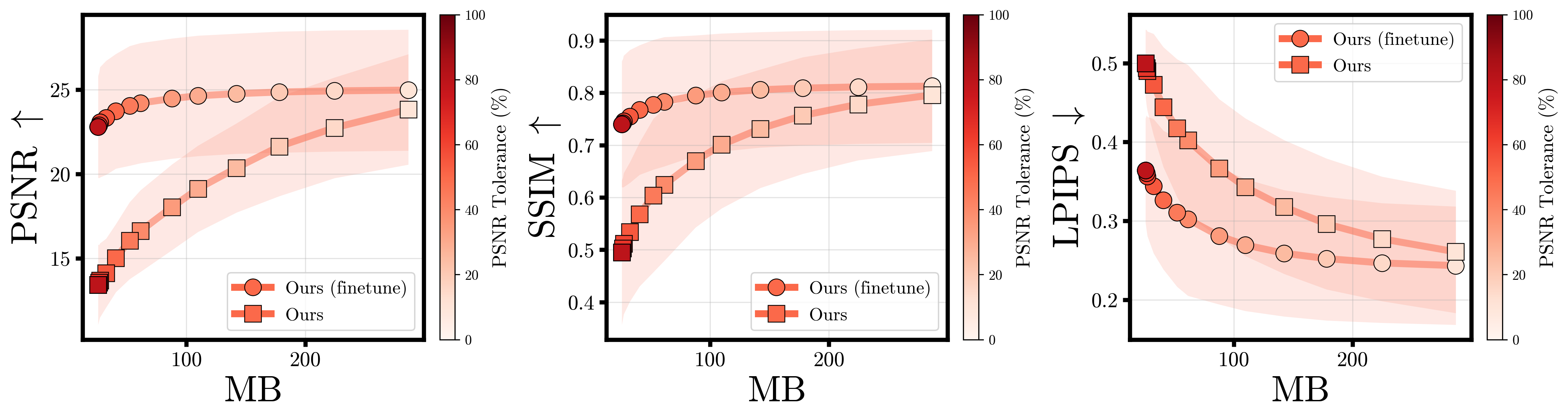}
    \caption{
    Instead of measuring each image fidelity metric against rendering costs (FPS) as in \autoref{fig:ex-pruning}, we report changes as a function of the pruned reconstruction's memory size in megabytes (MB). The trade-off observed is similar, in that higher PSNR loss tolerances encourage more aggressive pruning under the CRC constraints, resulting in more compact representations (MB size shrinks from right to left along the $x$-axis).
    }
    \label{fig:app-risk-control-size-all}
  \end{subfigure}
  \caption{
  \textbf{Additional pruning diagnostics with conformal risk control.} Risk-controlled pruning via CRC directly controls PSNR degradation, but we report additional SSIM/LPIPS \emph{vs.} FPS and fidelity \emph{vs.} memory curves as complementary diagnostics for image fidelity, speed, and compactness trade-offs.
  }
  \label{fig:app-risk-control-extra}
\end{figure}

\paragraph{Pruning with Conformal Risk Control.} Although our use of CRC in \autoref{subsec:exp-pruning-control} directly targets control of PSNR losses, we also measure complementary quality--efficiency and quality--memory trade-offs in \autoref{fig:app-risk-control-ssim-lpips} and \autoref{fig:app-risk-control-size-all}. The SSIM \emph{vs.} FPS and LPIPS \emph{vs.} FPS curves in \autoref{fig:app-risk-control-ssim-lpips} diagnose whether the trade-offs observed in \autoref{fig:ex-pruning} also translate to other structural and perceptual quality metrics, while the fidelity \emph{vs.} memory curves in \autoref{fig:app-risk-control-size-all} quantify the resulting compactness of the pruned 3D-GS representation, rather than its rendering efficiency as measured via FPS. Our results remain consistent in that relaxing the PSNR loss tolerance improves rendering speed \emph{and} reduces memory footprint and holds across different fidelity metrics, and finetuning consistently improves the pruning trade-off. 

\noindent Our main pruning results in \autoref{subsec:exp-pruning-control} rely on measuring and ranking primitives by their sensitivity $u_{\text{S}}(\vp)$. Since pruning only necessitates a per-primitive ranking, any viable 3D-intrinsic score is applicable, and we ablate our design choice by ranking primitives using their visibility $u_{\text{V}}(\vp)$ instead. As seen in \autoref{tab:pruning_scores}, empirically observed PSNR drops remain within the risk-controlling tolerance $\epsilon$, and interestingly pruning using scores $u_{\text{V}}(\vp)$ can remove more primitives than the sensitivity score following \citet{hanson2025pup}, at the cost of a stronger trade-off in empirical drops for fine-tuning.

\begin{table}[h]
\centering
\caption{
\textbf{Risk-controlled pruning for two different 3D-intrinsic uncertainty scores.} Risk-controlled pruning using either primitive ranking via $u_{\text{S}}(\vp)$ or $u_{\text{V}}(\vp)$ is evaluated at two tolerated PSNR drops $\epsilon \in \{0.3, 0.4\}$. Emp.\ drop denotes the observed loss $\ell_{\text{rel}}$ on test views. Finetuning (FT) follows the one-step PUP 3D-GS schedule as in our main experiments. All results are averaged over 19 scenes (\autoref{sec:exp}).
}
\label{tab:pruning_scores}
\small
\setlength{\tabcolsep}{4pt}
\begin{tabular}{lcccccc}
\toprule 
& \multicolumn{2}{c}{\textbf{Emp.\ Drop (\%)}} & \multicolumn{2}{c}{\textbf{Emp.\ Drop, FT (\%)}} & \multicolumn{2}{c}{\textbf{Pruned Frac. (\%)}} \\
\cmidrule(lr){2-3}\cmidrule(lr){4-5}\cmidrule(lr){6-7}
\textbf{Tolerance rate} $\boldsymbol{\epsilon}$ & $u_{\text{S}}(\vp)$ & $u_{\text{V}}(\vp)$ & $u_{\text{S}}(\vp)$ & $u_{\text{V}}(\vp)$ & $u_{\text{S}}(\vp)$ & $u_{\text{V}}(\vp)$ \\
\midrule
30\% & 22.7 & 21.4 & 1.2 & 1.9 & 78.2 & 87.6 \\
40\% & 32.7 & 28.7 & 2.9 & 4.8 & 86.8 & 93.4 \\
\bottomrule
\end{tabular}
\end{table}


\paragraph{Unlabeled Feedforward Model Ranking.} We motivate our model ranking experiment and protocol in \autoref{app:exp-details-model-selection}, asking whether conformal information can help rank feedforward 3D-GS models when ground-truth labels are unavailable to evaluate supervised fidelity metrics such as PSNR. We thus investigate if unsupervised and easily computable conformal interval widths can instead act as a meaningful proxy for such a metric.

\noindent Our model ranking results for the four considered feedforward 3D-GS models on both within-dataset (RE10K $\rightarrow$ RE10K) and across-dataset ranking transfers (RE10K $\rightarrow$ DTU) are given in \autoref{tab:uncertainty_lf}. We observe that model ranking on the basis of conformal interval widths (with narrower intervals indicating a more favorable model) is able to reproduce the PSNR-induced ranking in both settings, even as the performance ranking changes when evaluating across datasets. Although conformal coverage may no longer be guaranteed for such transfers due to exchangeability considerations, `heuristic' interval widths nonetheless capture meaningful predictive uncertainty to reflect image fidelity and observed changes in performance. This suggests that when ground-truth target views are unavailable, unsupervised interval widths can act as a viable proxy for model ranking even under degradations and performance changes.


\begin{table}[h]
\centering
\caption{
\textbf{Unlabeled feedforward model ranking.} We evaluate and rank the four models indexed as (1) DepthSplat~\cite{Xu_2025_CVPR}, (2) IDESplat~\cite{long2026idesplat}, (3) TranSplat~\cite{zhang2025transplat}, and (4) SelfSplat~\cite{kang2025selfsplat}, both on 38 held-out RealEstate10K (RE10K) scenes~\cite{zhou2018stereo} and, zero-shot, on 40 DTU scans ~\cite{jensen2014large}. Each entry ranks models best to worst by criterion (highest PSNR or narrowest interval). Conformal calibration is done using each model's color variance score $u_{\text{C}}(\vp)$ on RE10K. Model rankings induced by conformal interval width reproduce the PSNR rankings in both data transfer cases, even as the PSNR's initial ranking changes (on DTU, DepthSplat and IDESplat switch order), acting as a viable proxy.
}
\label{tab:uncertainty_lf}
\setlength{\tabcolsep}{8pt}
\resizebox{0.40\linewidth}{!}{%
\begin{tabular}{lcc}
\toprule
\textbf{Data Transfer} & \textbf{PSNR ($\uparrow$)} & \textbf{Width ($\downarrow$)} \\
\midrule
RE10K $\rightarrow$ RE10K & 1, 2, 3, 4 & 1, 2, 3, 4 \\
RE10K $\rightarrow$ DTU   & 2, 1, 3, 4 & 2, 1, 3, 4 \\
\bottomrule
\end{tabular}%
}
\end{table}

\paragraph{Densification of Sparse Reconstructions.} We also evaluate whether conformal uncertainty can help identify primitives that should be refined, or densified, under sparse supervision (details in \autoref{app:exp-details-densify-sparse}). \autoref{tab:db_main} reports the quantitative results for the sparse-view setting on DB. Using conformal uncertainty via sensitivity scores $u_{\text{S}}(\vp)$ to rank primitives improves PSNR by $+0.19$ dB over standard 3D-GS densification. Although modest, this gain is interesting since uncertainty enters only as a lightweight ranking signal at every 500th-iteration selection step of the fixed densification schedule. Because the \emph{split-and-clone} budget is unchanged, the gain indeed originates from better targeting of primitives for refinement, rather than increased model capacity. Reflecting the plug-in design of our framework, replacing sensitivity $u_{\text{S}}(\vp)$ with our other 3D-intrinsic score, visibility $u_{\text{V}}(\vp)$, yields a comparable gain of $+0.16$ dB.


\begin{table}[h]
\centering
\caption{\textbf{Densification of sparse reconstructions.} On DB, using conformal information as a lightweight ranking signal for \emph{split-and-clone} operations under a sparse reconstruction setting can improve reconstruction fidelity relative to standard 3D-GS densification. \\}
\label{tab:db_main}
\setlength{\tabcolsep}{4pt}
\renewcommand{\arraystretch}{1.0}
\begin{tabular}{lcccc}
\toprule
\textbf{Method} & \textbf{PSNR} ($\uparrow$) & \textbf{SSIM} ($\uparrow$) & \textbf{LPIPS} ($\downarrow$) & \textbf{Size (MB, $\downarrow$)} \\
\midrule
3D-GS & 15.87 & 0.587 & 0.496 & 298.0 \\
Conformal 3D-GS & 16.06 & 0.595 & 0.499 & 309.5 \\
\bottomrule
\end{tabular}
\end{table}

\begin{figure}[h]
    \centering
    \includegraphics[width=0.47\textwidth]{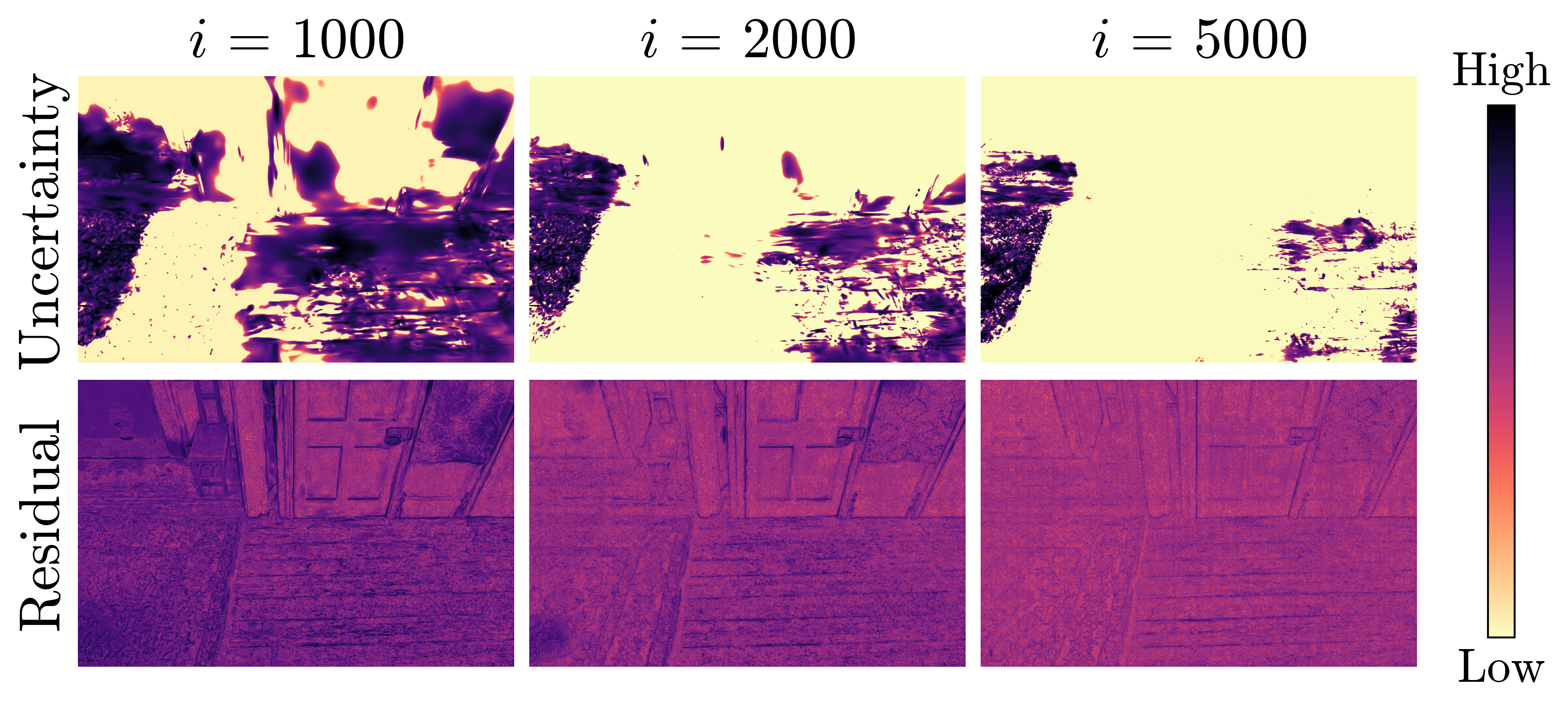}
    \includegraphics[width=0.47\textwidth]{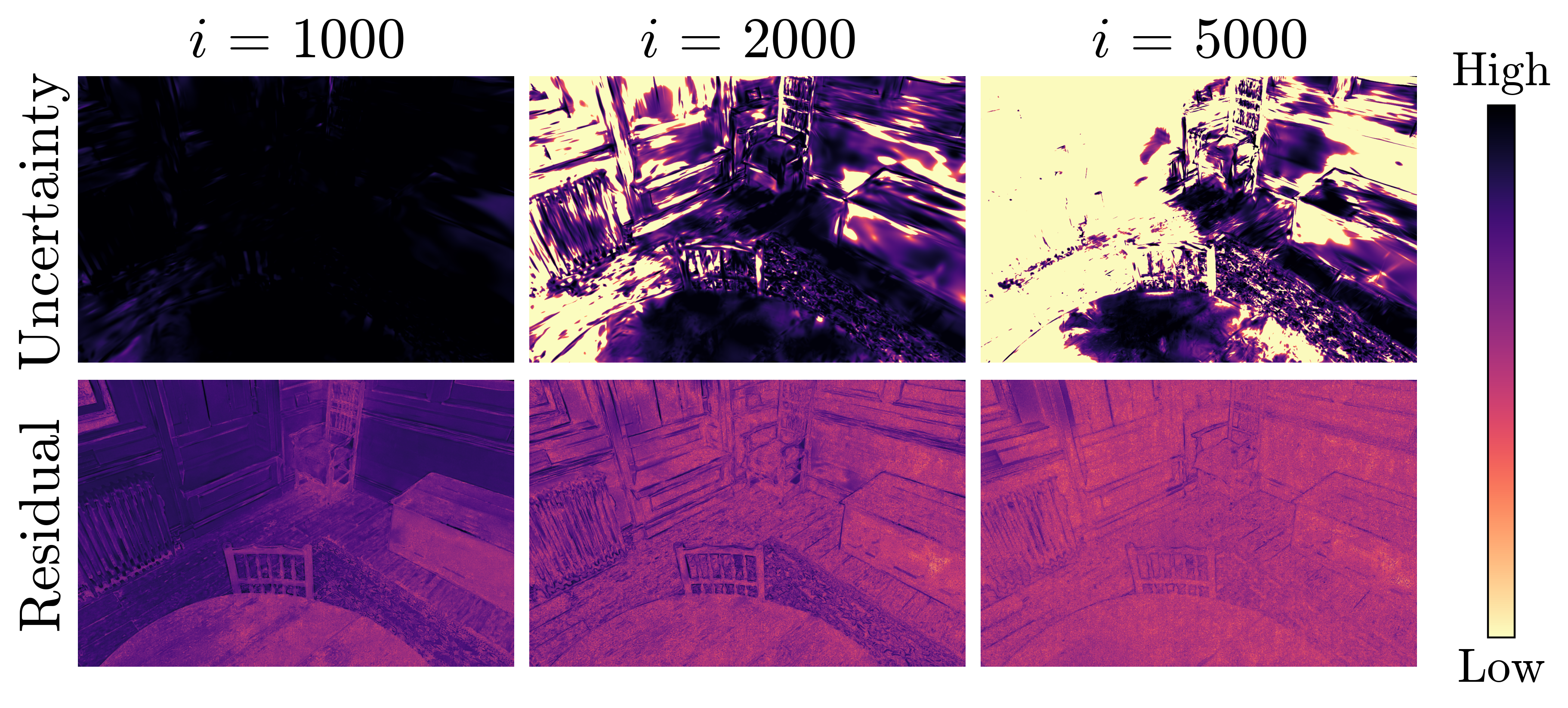}
    \caption{
    \textbf{Densification trajectories} (\autoref{app:exp-details-densify-sparse})\textbf{.} For two views, we visualize residual and conformal uncertainty maps based on sensitivity $u_{\text{S}}(\vp)$ at optimization iterations $i \in \{1000, 2000, 5000\}$. Both decrease jointly over time, indicating targeted refinement of difficult-to-model reconstruction regions.
    }
    \label{fig:ex-densification}
\end{figure}

\noindent Qualitative trajectories in \autoref{fig:ex-densification} further show uncertainty and residual error decreasing jointly over iterations, consistent with targeted refinement of unresolved regions.

\end{document}